\newcommand*{\TMLR}{}
\newcommand*{\TMLRPREPRINT}{}

\ifdefined\ARXIV

\documentclass{article} %
\usepackage[table]{xcolor}
\usepackage{arxiv}
\setcitestyle{numbers,square,comma}
\usepackage{libertine} % Different font style
\usepackage{pifont}
\usepackage{footmisc}
\usepackage{hyperref}
\definecolor{myblue}{rgb}{0.15,0.35,0.8}
\hypersetup{ %
	pdftitle={},
	pdfauthor={},
	pdfsubject={},
	pdfkeywords={},
	colorlinks=true,
	linkcolor=myblue,
	citecolor=myblue,
	filecolor=myblue,
	urlcolor=myblue
}
\usepackage{url}

\def\papertitle{The Promises and Perils of Numerical Readouts \\ for Language Model Forecasters} % Used for defining main title
\def\runningtitle{The Promises and Perils of Numerical Readouts for Language Model Forecasters} % Defines the running title on the top of each page

\title{\papertitle}

\newcommand{\aff}[1]{\textsuperscript{\normalfont #1}}
\author{
	Author 1\aff{$\dagger$}, Author 2\aff{$\dagger$}, Author 3\aff{$\ddagger$} \\[2mm]
	\textsuperscript{$\dagger$ }First Institution \; \textsuperscript{$\ddagger$ }Second Institution
}

\fi

\ifdefined\NEURIPS
	\PassOptionsToPackage{numbers}{natbib}
	\documentclass{article}
	\ifdefined\CAMREADY
		\usepackage[final,main]{neurips_2025}
	\else
		\usepackage{neurips_2025}
	\fi
	\usepackage{footmisc}
	\usepackage[utf8]{inputenc} 
	\usepackage[T1]{fontenc}    
	 \usepackage{xcolor}
	\usepackage{hyperref}
	\definecolor{myblue}{rgb}{0.176,0.372,0.85}
	\hypersetup{ %
		pdftitle={},
		pdfauthor={},
		pdfsubject={},
		pdfkeywords={},
		colorlinks=true,
		linkcolor=myblue,
		citecolor=myblue,
		filecolor=myblue,
		urlcolor=myblue}
	\usepackage{url}            	
	\usepackage{booktabs}       
	\usepackage{amsfonts}       
	\usepackage{nicefrac}       	
	\usepackage{microtype}      
\fi

\ifdefined\CVPR
	\documentclass[10pt,twocolumn,letterpaper]{article}
	\usepackage{footmisc}
	\usepackage{cvpr}
	\usepackage{times}
	\usepackage{epsfig}
	\usepackage{graphicx}
	\usepackage{amsmath}
	\usepackage{amssymb}
	\usepackage[square,comma,numbers]{natbib}
\fi
\ifdefined\AISTATS
	\documentclass[twoside]{article}
	\ifdefined\CAMREADY
		\usepackage[accepted]{aistats2015}
	\else
		\usepackage{aistats2015}
	\fi
	\usepackage{url}
	\usepackage[round,authoryear]{natbib}
\fi
\ifdefined\ICML
	\documentclass{article}
	\usepackage{footmisc}
	\usepackage{microtype}
	\usepackage{graphicx}
	\usepackage{booktabs}
	\usepackage{xcolor}
	\usepackage{hyperref}
	\definecolor{myblue}{rgb}{0.176,0.372,0.85}
	\hypersetup{ %
		pdftitle={},
		pdfauthor={},
		pdfsubject={},
		pdfkeywords={},
		colorlinks=true,
		linkcolor=myblue,
		citecolor=myblue,
		filecolor=myblue,
		urlcolor=myblue}

	\ifdefined\CAMREADY
		\usepackage[accepted]{icml2021}
	\else
		\usepackage{icml2021}
	\fi
\fi
\ifdefined\ICLR
	\documentclass{article}
	\usepackage{iclr2027_conference,times}
	\usepackage{footmisc}
	\usepackage{xcolor}
	\usepackage{hyperref}
	\definecolor{myblue}{rgb}{0.176,0.372,0.85}
	\hypersetup{ %
		pdftitle={},
		pdfauthor={},
		pdfsubject={},
		pdfkeywords={},
		colorlinks=true,
		linkcolor=myblue,
		citecolor=myblue,
		filecolor=myblue,
		urlcolor=myblue}
	\usepackage{url}

	\ifdefined\CAMREADY
		\iclrfinalcopy
	\fi
\fi
\ifdefined\TMLR
	\documentclass[10pt]{article}
	\ifdefined\TMLRPREPRINT
		\usepackage[preprint]{tmlr}
	\else
		\ifdefined\CAMREADY
			\usepackage[accepted]{tmlr}
		\else
			\usepackage{tmlr}
		\fi
	\fi
	\usepackage{xcolor}
	\usepackage{hyperref}
	\definecolor{myblue}{rgb}{0.176,0.372,0.85}
	\hypersetup{
		colorlinks=true,
		linkcolor=myblue,
		citecolor=myblue,
		filecolor=myblue,
		urlcolor=myblue}
	\usepackage{url}
	\newcommand{\aff}[1]{\textsuperscript{\normalfont #1}}

\fi
\ifdefined\COLT
	\ifdefined\CAMREADY
		\documentclass{colt2017}
	\else
		\documentclass[anon,12pt]{colt2017}
	\fi
	\usepackage{times}
\fi

\usepackage{dsfont}
\usepackage{booktabs,multirow}       % professional-quality tables
\usepackage{makecell}  % line breaks within table cells
\newsavebox{\figrowbox}  % a plot and a table side by side: their boxes, and the
\newsavebox{\tabrowbox}  % height of the taller one, so both are centred within it
\newlength{\figrowheight}  % and their captions start level
\usepackage{color}
\usepackage{amsfonts}
\usepackage{algorithm}
\usepackage{algorithmic}
\usepackage{graphicx}
\usepackage{nicefrac}
\usepackage{bbm}
\usepackage{wrapfig}
\usepackage{xcolor}
\usepackage{tikz}
\usepackage[skins,theorems]{tcolorbox}
\usepackage[titletoc,title]{appendix}
\usepackage{stmaryrd}
\usepackage{comment}
\usepackage{endnotes}
\usepackage{hyperendnotes}
\usepackage{enumerate}
\usepackage{enumitem}
\usepackage[normalem]{ulem}
	
\ifdefined\TMLR
\else
	\usepackage{titlesec}
\fi
\ifdefined\COLT
\else
	\usepackage{amsmath,amsthm,amssymb,mathtools}
\fi
\usepackage[small]{caption}
\usepackage[caption = false]{subfig}

\usepackage[extdef=true]{delimset}
\usepackage{zref-clever}
\zcsetup{
  abbrev = false,
  cap = true,
  nameinlink = false,
  hyperref = true 
}

\ifdefined\COLT
	\newtheorem{claim}[theorem]{Claim}
	\newtheorem{fact}[theorem]{Fact}
	\newtheorem{procedure}{Procedure}
	\newtheorem{conjecture}{Conjecture}	
	\newtheorem{hypothesis}{Hypothesis}	
	
\else
	\newtheorem{lemma}{Lemma}

	\newtheorem{proposition}{Proposition}

	\newtheorem{remark}{Remark}

	\theoremstyle{definition}
	
\fi

\definecolor{green}{rgb}{0.0, 0.5, 0.0}

\definecolor{xcolor-gray}{gray}{0.95}

\definecolor{bg_lightblue}{rgb}{0.9529,0.9725,1}
\definecolor{darkolive}{rgb}{0.1607,0.1803,0.1176}
\tcbset{
	takeawaybox/.style={
		top=10pt,
		bottom=5pt,
		colback=bg_lightblue,
		colframe=darkolive,
		colbacktitle=darkolive,
		boxrule=1pt,
		enhanced,
		center,
		attach boxed title to top left={yshift=-0.1in,xshift=0.08in},
		boxed title style={boxrule=0pt,colframe=white}
	}
}
\newtcolorbox[auto counter]{takeawaybox}[2][]{
	takeawaybox,
	title=Takeaway~\thetcbcounter: #2,#1
}
\newtcolorbox{promptbox}[1]{enhanced, colback=bg_lightblue, colframe=darkolive, boxrule=0.5pt, arc=2pt, top=9pt, bottom=4pt, left=4pt, right=4pt, fonttitle=\footnotesize\bfseries\sffamily, coltitle=white, colbacktitle=darkolive, attach boxed title to top left={yshift=-2mm, xshift=4mm}, boxed title style={boxrule=0pt, arc=1.5pt, top=1pt, bottom=1pt, left=4pt, right=4pt}, title={#1}, fontupper=\footnotesize}  % prompt templates
\newcommand{\reasoninghl}[1]{{\setlength{\fboxsep}{1pt}\colorbox{yellow!50}{#1}}}  % highlight within example reasoning traces

\def\be{\begin{equation}}
	\def\ee{\end{equation}}
\def\beas{\begin{eqnarray*}}
	\def\eeas{\end{eqnarray*}}
\def\bea{\begin{eqnarray}}
	\def\eea{\end{eqnarray}}
\newcommand{\hbf}{{\mathbf h}}
\newcommand{\xbf}{{\mathbf x}}
\newcommand{\ybf}{{\mathbf y}}

\newcommand{\ubf}{{\mathbf u}}

\newcommand{\wbf}{{\mathbf w}}

\newcommand{\ebf}{{\mathbf e}}
\newcommand{\gbf}{{\mathbf g}}

\newcommand{\cbf}{{\mathbf c}}

\newcommand{\obf}{{\mathbf o}}
\newcommand{\pbf}{{\mathbf p}}
\newcommand{\qbf}{{\mathbf q}}

\newcommand{\0}{{\mathbf 0}}

\newcommand{\Y}{{\mathcal Y}}
\newcommand{\OO}{{\mathcal O}}

\newcommand{\EE}{\mathop{\mathbb E}} % expectation operator
\newcommand{\R}{{\mathbb R}}

\newcommand{\lambdabf}{{\boldsymbol{\lambda}}}

\newcommand{\inprodnoflex}[2]{\langle{#1},{#2}\rangle}

\DeclareMathOperator*{\Var}{Var}

\DeclareMathOperator{\diag}{Diag}

\newcommand{\smax}{\mathrm{softmax}}

\newcommand{\sampleparse}{\textsc{Sample \& Parse}}
\newcommand{\linearhead}{\textsc{Linear Head}}
\newcommand{\tokenprob}{\textsc{Token Prob}}
\newcommand{\vocab}{\mathcal{V}}
\newcommand{\reasoning}{\cbf}
\newcommand{\forecast}{p}
\newcommand{\textforecast}{\forecast_{\mathrm{text}}}
\newcommand{\readout}{\forecast_\phi}
\newcommand{\gtoken}{\gbf_{\mathrm{token}}}
\newcommand{\gnum}{\gbf_{\mathrm{num}}}

\DeclareFontFamily{U}{mathx}{\hyphenchar\font45}
\DeclareFontShape{U}{mathx}{m}{n}{<-> mathx10}{}
\DeclareSymbolFont{mathx}{U}{mathx}{m}{n}
\DeclareMathAccent{\widebar}{0}{mathx}{"73}

\definecolor{darkspringgreen}{rgb}{0.09, 0.45, 0.27}
\usetikzlibrary{decorations.pathreplacing,calligraphy,arrows.meta,calc}
\usetikzlibrary{patterns}

\ifdefined\ENABLEENDNOTES
	\renewcommand{\theendnote}{\alph{endnote}} 
\else
	\renewcommand{\endnote}[1]{\null} 
\fi

\ifdefined\CVPR
	\usepackage[breaklinks=true,bookmarks=false]{hyperref}
	\ifdefined\CAMREADY
		\cvprfinalcopy 
	\fi
\fi

\ifdefined\ARXIV
	\newcommand*{\ABBR}{}
\fi
\ifdefined\ICML
	\newcommand*{\ABBR}{}
\fi
\ifdefined\NEURIPS
	\newcommand*{\ABBR}{}
\fi
\ifdefined\ICLR
	\newcommand*{\ABBR}{}
\fi
\ifdefined\TMLR
	\newcommand*{\ABBR}{}
\fi
\ifdefined\COLT
	\newcommand*{\ABBR}{}
\fi
\ifdefined\ABBR
	\newcommand{\eg}{{\it e.g.}}
	\newcommand{\ie}{{\it i.e.}}

	\newcommand{\vs}{{\it vs.}}

\fi

\ifdefined\TMLR
	\def\month{MM}
	\def\year{YYYY}
	\def\openreview{\url{https://openreview.net/forum?id=XXXX}}
\fi
\ifdefined\TMLRPREPRINT
	\fancypagestyle{firstpage}{%
		\fancyhf{}%
		\lhead{\smash{\rlap{\raisebox{-16pt}{\includegraphics[height=0.38in]{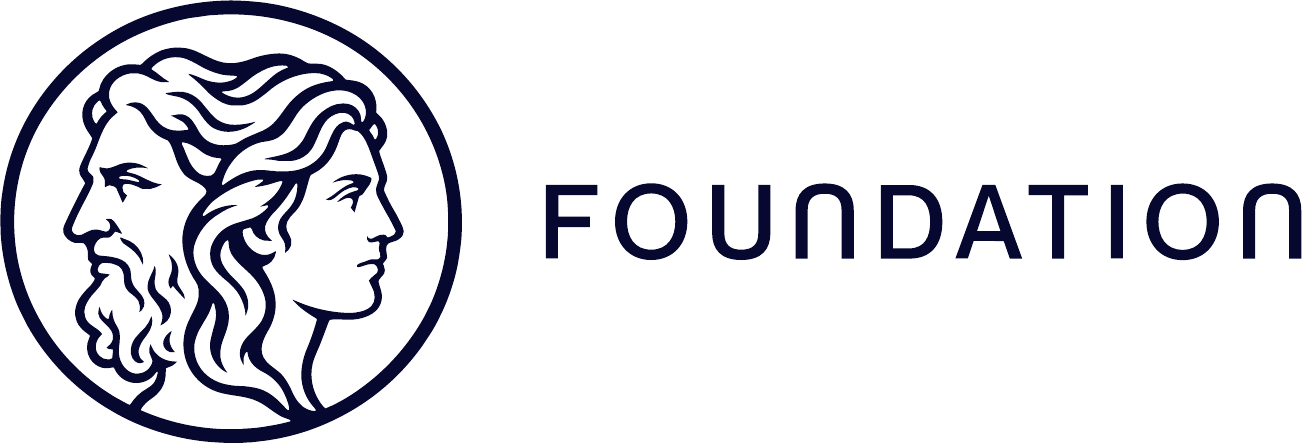}}}\rlap{\raisebox{-28pt}{\rule{\headwidth}{0.4pt}}}}}%
		\cfoot{\thepage}%
		\renewcommand{\headrulewidth}{0pt}}
\fi

\begin{document}
	
	% SPACING (only use when absolutely necessary!)
	% Use to control size below and above equations
	%	\setlength{\abovedisplayskip}{1.2pt}
	%	\setlength{\belowdisplayskip}{1.2pt}
	%	\setlength{\abovedisplayshortskip}{1.2pt}
	%	\setlength{\belowdisplayshortskip}{1.2pt}
	% Use to control size of itemize and enumerate environments
	%	\setenumerate{itemsep=0pt}
	%	\setitemize{itemsep=1pt}
	
	% TITLE AND AUTHORS
	\ifdefined\TMLR
		\title{The Promises and Perils of Numerical Readouts \\ for Language Model Forecasters}
		% Previous author style (names with affiliations) --- uncomment to restore
		% \author{
		% 	Author 1\aff{$\dagger$}, Author 2\aff{$\dagger$}, Author 3\aff{$\ddagger$} \\[2mm]
		% 	\mdseries \textsuperscript{$\dagger$ }First Institution \; \textsuperscript{$\ddagger$ }Second Institution
		% }
		\author{{\large \sc Foundation Labs}}
		\ifdefined\TMLRPREPRINT
			% Title moves down to clear the lowered header rule; the title--author gap shrinks by the same amount so the body stays put
			\vspace*{0pt}
			\setlength\aftertitskip{12pt}
		\fi
		\maketitle
		\ifdefined\TMLRPREPRINT
			\thispagestyle{firstpage}
		\fi
	\fi
	\ifdefined\ARXIV
		\maketitle
	\fi
	\ifdefined\NEURIPS
	\title{Paper Title}
		\author{
			Author 1 \\
			Author 1 Institution \\	
			\texttt{author1@email} \\
			\And
			Author 1 \\
			Author 1 Institution \\	
			\texttt{author1@email} \\
		}
		\maketitle
	\fi
	\ifdefined\CVPR
		\title{Paper Title}
		\author{
			Author 1 \\
			Author 1 Institution \\	
			\texttt{author1@email} \\
			\and
			Author 2 \\
			Author 2 Institution \\
			\texttt{author2@email} \\	
			\and
			Author 3 \\
			Author 3 Institution \\
			\texttt{author3@email} \\
		}
		\maketitle
	\fi
	\ifdefined\AISTATS
		\twocolumn[
		\aistatstitle{Paper Title}
		\ifdefined\CAMREADY
			\aistatsauthor{Author 1 \And Author 2 \And Author 3}
			\aistatsaddress{Author 1 Institution \And Author 2 Institution \And Author 3 Institution}
		\else
			\aistatsauthor{Anonymous Author 1 \And Anonymous Author 2 \And Anonymous Author 3}
			\aistatsaddress{Unknown Institution 1 \And Unknown Institution 2 \And Unknown Institution 3}
		\fi
		]	
	\fi
	\ifdefined\ICML
		\icmltitlerunning{Paper Title}
		\twocolumn[
		\icmltitle{Paper Title} 
		\icmlsetsymbol{equal}{*}
		\begin{icmlauthorlist}
			\icmlauthor{Author 1}{inst} % Add ''equal'' next to institution identifier if appropriate
			\icmlauthor{Author 2}{inst}
		\end{icmlauthorlist}
		\icmlaffiliation{inst}{Some Institute}
		\icmlcorrespondingauthor{Author 1}{author1@email}
		\icmlkeywords{}
		\vskip 0.3in
		]
		\printAffiliationsAndNotice{} % Add \icmlEqualContribution inside {} if appropriate
	\fi
	\ifdefined\ICLR
		\title{The Promises and Perils of Numerical \\ Readouts for Language Model Forecasters}
		\author{
			Author 1 \\
			Author 1 Institution \\
			\texttt{author1@email}
			\And
			Author 2 \\
			Author 2 Institution \\
			\texttt{author2@email}
			\And
			Author 3 \\ 
			Author 3 Institution \\
			\texttt{author3@email}
		}
		\maketitle
	\fi
	\ifdefined\COLT
		\title{Paper Title}
		\coltauthor{
			\Name{Author 1} \Email{author1@email} \\
			\addr Author 1 Institution
			\And
			\Name{Author 2} \Email{author2@email} \\
			\addr Author 2 Institution
			\And
			\Name{Author 3} \Email{author3@email} \\
			\addr Author 3 Institution}
		\maketitle
	\fi

	% ABSTRACT
	\begin{abstract}
There is growing hope that, given sufficient data and compute, reinforcement learning (RL) can turn language models into expert forecasters.
However, the standard approach of parsing the forecast from text that the model generates is unsatisfactory, as RL updates then merely encourage the model to ``do more of what worked best,'' rather than directly push the forecast toward the realized outcome.
We study whether this limitation can be remedied by instead using a numerical readout, which computes the forecast as a differentiable function of the model parameters.
We find that numerical readouts are indeed beneficial, but not without drawbacks.
On the one hand, they substantially accelerate the rate at which the training Brier score improves, in line with a theoretical analysis establishing that numerical readouts eliminate flat regions of the RL objective landscape, and can generalize better to held-out questions from a later time period.
On the other hand, these gains come at the cost of the forecast becoming inconsistent with the reasoning tokens that precede it, and of reduced robustness to slight shifts in the question distribution.
Seeking the best of both worlds, we then introduce a simple consistency regularization that penalizes deviations between the numerical and textual forecasts, and show that it can keep the forecast consistent with the reasoning while retaining much of the improvement in learning efficiency.
Overall, our results highlight both the promise of numerical readouts for training language model forecasters via RL and the pitfalls that must be addressed to realize it.
\end{abstract}

	% KEYWORDS
	\ifdefined\COLT
		\medskip
	\fi

	% Add main paper sections here
	
	% INTRODUCTION
	\section{Introduction}
\label{sec:intro}

Judgmental forecasting can support high-stakes decisions, such as setting economic policy or responding to geopolitical crises, by assigning probabilities to the outcomes of future events \citep{tetlock2016superforecasting}.
Doing so accurately involves gathering relevant information, reasoning about how events may unfold, and weighing incomplete evidence.
Given the broad world knowledge of language models and their ability to rapidly process large amounts of information, there is growing interest in applying them to forecasting \citep{zou2022forecasting,halawi2024approaching,schoenegger2024wisdom,karger2025forecastbench,yang2025llm}.
In particular, as shown in \citet{halawi2024approaching,schoenegger2024wisdom}, general-purpose language models already approach, and in some settings match, the accuracy of human crowd forecasts.
Yet, how to further hone their forecasting abilities beyond this level through dedicated training remains a central challenge.

Reinforcement learning (RL) has shown remarkable success in improving the ability of language models to perform other complex tasks, such as mathematical reasoning and coding \citep{lambert2024tulu,guo2025deepseek,team2026kimi,yang2026nemotron}.
A key property underlying these successes is the availability of verifiable rewards, which automatically check whether an output is correct (even if not always perfectly).
Fortunately, judgmental forecasting lends itself well to this paradigm.
By training on past questions that have resolved, one can reward the probabilistic forecasts of a model by scoring them against the known outcomes.
This gives rise to the hope that, given sufficient data and compute, standard RL approaches could turn language models into expert forecasters.
Indeed, recent work has provided initial evidence that training language models via RL can lead to more accurate forecasts \citep{turtel2025outcome,chandak2025scaling,turtel2026future,turtel2026proper,scott2026forecasting,ye2026alphabet}.

However, the signal provided by resolved questions differs fundamentally from the verifiable rewards used in domains such as mathematical reasoning and coding.
In those domains, a proposed solution is checked for correctness and assigned a binary reward.
In forecasting, by contrast, the resolution of a question can be viewed as a noisy label in a regression problem, where the target is a probability or, more generally, a distribution over outcomes.
Standard RL approaches leverage this structure only to a limited extent.
Namely, the language model is typically instructed to generate reasoning tokens followed by a final forecast written as text, from which the predicted distribution is parsed.
We refer to this forecasting method as \sampleparse.
Under \sampleparse, although the reward of each forecast reflects its distance from the realized outcome, \eg, via the Brier score \citep{brier1950verification}, it serves only to reweight the sampled outputs, so RL updates amount to encouraging the model to ``do more of what worked best.''
This is unsatisfactory, as it provides little direction of improvement toward the realized outcome when the sampled forecasts are~poor.

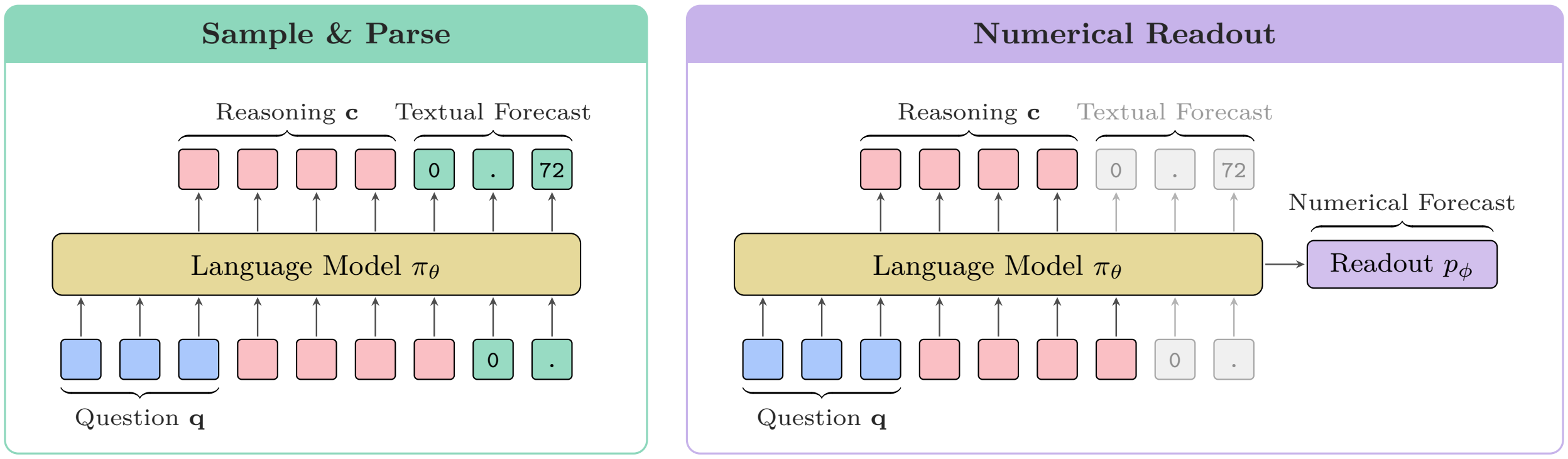
\begin{figure*}[t]
	\begin{center}
		% Figure 1: Sample & Parse vs a numerical readout. Input inside a figure environment; needs the
% TikZ libraries arrows.meta, calc, decorations.pathreplacing and calligraphy, and the macros
% of notation.tex.
\begin{tikzpicture}[
  every node/.style={font=\small},
  box/.style={inner sep=0pt, rounded corners=1.2pt, line width=0.4pt, draw=black},
  tok/.style={box, minimum size=4.2mm, font=\ttfamily\scriptsize, text height=1.45ex, text depth=1.6pt},
  q/.style={tok, fill=readoutsBlue!35!white},
  c/.style={tok, fill=readoutsRed!30!white},
  sp/.style={tok, fill=readoutsSp!45!white},
  unused/.style={tok, fill=black!6, draw=black!35, text=black!45},
  title/.style={font=\small\bfseries, text=black!85, text height=1.6ex, text depth=1.3pt},
  arr/.style={-{Stealth[length=2.6pt,width=2.4pt]}, line width=0.45pt, black!70},
  unusedarr/.style={arr, black!30},
  brc/.style={decorate, decoration={calligraphic brace, amplitude=3pt}, line width=0.6pt, black!70},
  panel/.style={draw=#1, line width=0.6pt, rounded corners=4pt},
  lbl/.style={font=\fontsize{7.1pt}{8.6pt}\selectfont, black!85, text height=1.6ex, text depth=0.5ex},
]
% Method colors match the plots (paper_figures.METHOD_COLORS in foundation): Sample & Parse is
% aqua and the numerical readout is the Linear Head purple. The others are from the palette of
% Jelassi et al. (2024).
\definecolor{readoutsSp}{HTML}{1BAF7A}
\definecolor{readoutsNr}{HTML}{9A74D8}
\definecolor{readoutsBlue}{HTML}{0C61F5}
\definecolor{readoutsRed}{HTML}{ED2939}
\definecolor{readoutsTan}{HTML}{D9C464}
\def\pitch{0.62}
\def\yin{0}
\def\ylm{1.0}
\def\yout{2.0}
\def\ytitle{3.42}
\def\xreadout{8*\pitch+0.765}  % left edge of the readout box
\def\wreadout{2.0}
% panel frames: left edge, right edges of the two panels, bottom and top
\def\framel{-0.8}
\def\framespr{8*\pitch+1.0}
\def\framenrr{\xreadout+\wreadout+0.7}
\def\frameb{-0.99}
\def\framet{3.72}
\def\headerh{0.6}

% language model bar from x = #1 to x = #2
% panel frame from x = #2 to x = #3 in color #1, with a header band of the same color
\newcommand{\panelframe}[3]{%
  \begin{scope}
    \clip[rounded corners=4pt] (#2,\frameb) rectangle (#3,\framet);
    \fill[#1] (#2,{\framet-\headerh}) rectangle (#3,\framet);
  \end{scope}
  \draw[panel=#1] (#2,\frameb) rectangle (#3,\framet);}
\newcommand{\lmbar}[2]{%
  \node[box, fill=readoutsTan!65!white, rounded corners=3pt, minimum height=6.5mm, font=\fontsize{8.5pt}{10pt}\selectfont, text height=1.6ex, text depth=0.8pt,
        minimum width={((#2)-(#1))*1cm}] at ({((#1)+(#2))/2},\ylm) {Language Model $\pi_\theta$};}
\newcommand{\inarrow}[2][arr]{\draw[#1] ({#2*\pitch},{\yin+0.24}) -- ({#2*\pitch},{\ylm-0.345});}
\newcommand{\outarrow}[2][arr]{\draw[#1] ({#2*\pitch},{\ylm+0.345}) -- ({#2*\pitch},{\yout-0.24});}
% brace under (over) positions #1..#2 of the input (output) row, labelled #3
\newcommand{\inbrace}[3]{\draw[brc] ({#2*\pitch+0.21},{\yin-0.3}) -- ({#1*\pitch-0.21},{\yin-0.3})
        node[lbl, midway, below=0.5pt] {#3};}
\newcommand{\outbrace}[4][]{\draw[brc,#1] ({#2*\pitch-0.21},{\yout+0.3}) -- ({#3*\pitch+0.21},{\yout+0.3})
        node[lbl, midway, above=0.6pt, #1] {#4};}

\begin{scope}
  \panelframe{readoutsSp!50!white}{\framel}{\framespr}
  \node[title] at ({(\framel+\framespr)/2},\ytitle) {Sample \& Parse};
  \foreach \i in {0,1,2} {\node[q] at ({\i*\pitch},\yin) {};}
  \foreach \i in {3,...,6} {\node[c] at ({\i*\pitch},\yin) {};}
  \node[sp] at ({7*\pitch},\yin) {0};
  \node[sp] at ({8*\pitch},\yin) {.};
  \foreach \i in {0,...,8} {\inarrow{\i}}
  \lmbar{-0.3}{8*\pitch+0.3}
  \foreach \i in {2,...,8} {\outarrow{\i}}
  \foreach \i in {2,...,5} {\node[c] at ({\i*\pitch},\yout) {};}
  \node[sp] at ({6*\pitch},\yout) {0};
  \node[sp] at ({7*\pitch},\yout) {.};
  \node[sp] at ({8*\pitch},\yout) {72};
  \inbrace{0}{2}{Question $\qbf$}
  \outbrace{2}{5}{Reasoning $\reasoning$}
  \outbrace{6}{8}{Textual Forecast}
\end{scope}

\begin{scope}[xshift={(\framespr+0.42-\framel)*1cm}]
  \panelframe{readoutsNr!55!white}{\framel}{\framenrr}
  \node[title] at ({(\framel+\framenrr)/2},\ytitle) {Numerical Readout};
  \foreach \i in {0,1,2} {\node[q] at ({\i*\pitch},\yin) {};}
  \foreach \i in {3,...,6} {\node[c] at ({\i*\pitch},\yin) {};}
  \node[unused] at ({7*\pitch},\yin) {0};
  \node[unused] at ({8*\pitch},\yin) {.};
  \foreach \i in {0,...,6} {\inarrow{\i}}
  \foreach \i in {7,8} {\inarrow[unusedarr]{\i}}
  \lmbar{-0.3}{8*\pitch+0.3}
  \foreach \i in {2,...,5} {\outarrow{\i}}
  \foreach \i in {6,7,8} {\outarrow[unusedarr]{\i}}
  \foreach \i in {2,...,5} {\node[c] at ({\i*\pitch},\yout) {};}
  \node[unused] at ({6*\pitch},\yout) {0};
  \node[unused] at ({7*\pitch},\yout) {.};
  \node[unused] at ({8*\pitch},\yout) {72};
  \node[box, fill=readoutsNr!45!white, rounded corners=2pt, minimum height=5mm, minimum width=\wreadout cm,
        font=\footnotesize, text height=1.6ex, text depth=2.5pt, anchor=west] (readout) at ({\xreadout},\ylm) {Readout $\readout$};
  \draw[arr] ({8*\pitch+0.33},\ylm) -- ($(readout.west)-(0.02,0)$);
  \inbrace{0}{2}{Question $\qbf$}
  \outbrace{2}{5}{Reasoning $\reasoning$}
  \outbrace[black!40]{6}{8}{Textual Forecast}
  \draw[brc] ($(readout.north west)+(0.05,0.09)$) -- ($(readout.north east)+(-0.05,0.09)$)
        node[lbl, midway, above=0.6pt] {Numerical Forecast};
\end{scope}
\end{tikzpicture}%
	\end{center}
	\vspace{-2mm}
	\caption{
        \textbf{\sampleparse~\vs~numerical readouts.}
        \sampleparse~is the standard approach for producing a forecast with a language model $\pi_\theta$.
        Given a binary forecasting question $\qbf$, the language model samples reasoning tokens $\reasoning$ followed by a textual forecast, which is parsed into a probability $\textforecast$.
        By contrast, a numerical readout $\readout$ computes the forecast after the reasoning as a differentiable function of its parameters $\phi$, which include the language model parameters $\theta$ and any additional readout parameters.
        Note that the language model may still write a textual forecast (grayed out), but it is not used as the forecast.
    }
	\label{fig:readouts_illustration}
\end{figure*}

In this work, we investigate whether this limitation can be remedied by modifying how the forecast is produced by the language model.
Specifically, we consider replacing \sampleparse~with a \emph{numerical readout}: after the language model generates its reasoning, the forecast is computed as a differentiable function of the model parameters rather than parsed from sampled text; see \zcref{fig:readouts_illustration} for an illustration.
% A prominent example is applying a linear head over the hidden representation of the final reasoning token.
The appeal of numerical readouts lies in the structure of the resulting gradient.
Beyond the component present under \sampleparse, which reweights sampled outputs according to their rewards, the gradient includes a component that directly pushes the forecast toward the realized outcome.
Recently, \citet{zhang2026real} showed the promise of numerical readouts for training language model judges.
Our goal is to determine whether numerical readouts make the training of language model forecasters via RL more effective, by examining their impact on optimization speed and generalization.

\subsection{Main Contributions}
\label{sec:intro:contrib}

Focusing on questions with binary outcomes, which are prevalent in real-world forecasting (\eg, on prediction markets such as Polymarket), we begin by theoretically formalizing an optimization benefit of numerical readouts (\zcref{sec:theory}): they avoid flat regions of the RL objective landscape that \sampleparse~encounters.
Specifically, we prove that under \sampleparse~the expected gradient and Hessian vanish whenever the forecasts that the model generates exhibit low variability, regardless of how far they are from the realized outcome or the baseline used in the RL updates.
% This builds on the fact that policy gradient objectives are flat when the reward variance is low \citep{razin2024vanishing,razin2025makes}.
By contrast, with a numerical readout, the gradient includes a component that pushes the forecast toward the realized outcome, which generally does not vanish as long as the forecast is far from that outcome.
This suggests that, at least from an optimization standpoint, numerical readouts may be preferable to \sampleparse.

We then demonstrate that this advantage bears out in practice by training Qwen3-8B and Qwen3-32B \citep{yang2025qwen3} via RL to forecast based on prefetched context (\zcref{sec:numerical_readouts_exps}).
We consider two numerical readouts: \emph{(i)} \linearhead, a linear head over the hidden representation of the final reasoning token, and \emph{(ii)} \tokenprob, the probability of the token \texttt{1} after the final reasoning token (a special case of RAIL \citep{lukasik2024regression}).
Consistent with our theory, on the Future-as-Label dataset \citep{turtel2026future}, numerical readouts reduce the training Brier score much faster than \sampleparse, and also generalize better to held-out questions from a time period after that of the training questions.

However, we find that these gains come with major drawbacks.
Since nothing requires the numerical forecast to agree with the reasoning that precedes it, the two in many cases contradict each other, which rarely occurs for \sampleparse.
These mismatches are undesirable, as the reasoning is often needed to decide whether to trust a forecast and how to act on it.
Moreover, numerical readouts can harm robustness.
On a differently curated set of questions, numerical readouts mostly perform worse than the trivial base rate predictor, whereas \sampleparse~roughly matches or improves upon it.

Seeing that numerical readouts can improve the efficiency of learning, but at the cost of decoupling the forecast from the reasoning, a natural question is whether one can achieve the best of both worlds.
That is, can we retain the benefits of numerical readouts while mitigating the drawbacks?
We show that this is possible via a simple consistency regularization, which penalizes deviations between the numerical and textual forecasts (\zcref{sec:consistency_reg}).
While the regularization trades off some of the performance gains of the numerical forecast for consistency, there exist regularization strengths for which the forecasts remain consistent with the reasoning and substantially outperform those of \sampleparse.

Overall, our results highlight both the promise of numerical readouts for training language model forecasters via RL and the pitfalls that must be addressed to realize it.

	% PRELIMINARIES
	\section{Preliminaries}
\label{sec:prelim}

\subsection{Training Language Model Forecasters via Reinforcement Learning}
\label{sec:prelim:lm_forecasting_via_rl}

Let $\vocab$ be a finite vocabulary of tokens and $\vocab^*$ denote the set of all finite-length token sequences.
We denote by $\theta$ the parameters of a language model $\pi_\theta$ that receives as input a prompt $\xbf \in \vocab^*$ and induces a distribution $\pi_\theta (\cdot | \xbf)$ over output sequences.
When applying RL in domains such as mathematical reasoning and coding \citep{lambert2024tulu,guo2025deepseek}, the prompt $\xbf$ describes a task and the output of the language model consists of reasoning tokens $\reasoning$ followed by a final output $\ybf$, which receives a reward $r (\xbf, \ybf) \in \R$.
The goal is to maximize the expected reward over a set of training prompts.

In forecasting, the prompt $\qbf \in \vocab^*$ is a question regarding a future event, where throughout this work we focus on questions with binary outcomes.
After the reasoning tokens $\reasoning$, the language model produces a forecast $\forecast \in [0, 1]$ standing for the probability that the event occurs.
The forecast then receives a reward $r (\qbf, z, \forecast) \in \R$ that depends on the resolution $z \in \{ 0, 1 \}$ of the question, where $z = 1$ if the event occurs and $z = 0$ otherwise.
Proper scoring rules, such as the Brier and log scores, are a natural choice of reward for forecasting since they encourage outputting the correct probability.
For concreteness, we focus on the negative Brier score reward (as in \citet{turtel2025outcome}), under which the expected reward for a question $\qbf$ with resolution $z$ is:
\[
V (\theta; \qbf, z) := \EE\nolimits_{(\reasoning, \forecast) \sim \pi_\theta (\cdot | \qbf)} \brk[s]*{ r (\qbf, z, \forecast) } = \EE\nolimits_{(\reasoning, \forecast) \sim \pi_\theta (\cdot | \qbf)} \brk[s]*{ - (\forecast - z)^2 }
\text{\,.}
\]
We consider the common practice of maximizing the expected reward via policy gradient methods, such as GRPO \citep{shao2024deepseekmath}, which iteratively update $\theta$ using sample-based gradient estimates.

\subsection{Sample \& Parse}
\label{sec:prelim:sample_parse}

\sampleparse~is the standard approach for producing forecasts with language models \citep{turtel2025outcome,chandak2025scaling,turtel2026future,scott2026forecasting,turtel2026proper,ye2026alphabet}.
Given a question $\qbf$, the language model samples reasoning tokens $\reasoning$ followed by a textual forecast $\ybf$, \ie, $(\reasoning, \ybf) \sim \pi_\theta (\cdot | \qbf)$, from which the forecasted probability $\textforecast$ is parsed (\zcref{fig:readouts_illustration}).\footnote{
    The template used to format questions instructs the language model to state its forecast at the end of its output in a format that is easy to parse (\eg, ``\texttt{Answer: \!\!\!\!\!\!\!\!\! <probability>}'').
}

\textbf{\sampleparse~gradient updates encourage the model to ``do more of what worked best.''}
The gradient of the expected reward under \sampleparse~is:
\begin{equation*}
\nabla_\theta V (\theta; \qbf, z) = \EE\nolimits_{(\reasoning, \ybf) \sim \pi_\theta (\cdot | \qbf)} \brk[s]1{ - (\textforecast - z)^2 \cdot \nabla_\theta \ln \pi_\theta (\reasoning, \ybf | \qbf) }
\text{\,.}
\end{equation*}
In its most basic form, a policy gradient update samples $(\reasoning^{(1)}, \ybf^{(1)}), \ldots, (\reasoning^{(K)}, \ybf^{(K)}) \sim \pi_\theta (\cdot | \qbf)$ and updates $\theta$ in the direction of $\frac{1}{K} \sum\nolimits_{i = 1}^K \brk1{ - (\textforecast^{(i)} - z)^2 - b } \cdot \nabla_\theta \ln \pi_\theta (\reasoning^{(i)}, \ybf^{(i)} | \qbf)$, where $\textforecast^{(i)}$ is the forecast parsed from $\ybf^{(i)}$ and $b \in \R$ is a baseline (\eg, the average reward of the sampled outputs).
Since the realized outcome $z$ enters only through the scalar weights $- (\textforecast^{(i)} - z)^2 - b$, the update encourages the model to favor the better among the forecasts it already samples, rather than directly pushing the forecast toward $z$.
Common heuristics, including the choice of baseline, reward normalization, or clipping, do not change this behavior.

\subsection{Numerical Readouts}
\label{sec:prelim:readouts}

Instead of parsing the forecast from sampled text, a \emph{numerical readout} computes it as a differentiable function of the language model parameters (\zcref{fig:readouts_illustration}).
Formally, given a question $\qbf$ and reasoning tokens $\reasoning \sim \pi_\theta (\cdot | \qbf)$, a numerical readout produces a forecast $\readout (\qbf, \reasoning) \in [0, 1]$ that is differentiable with respect to the parameters $\phi$, which include the language model parameters $\theta$ and any additional readout parameters.

We consider two types of numerical readouts.
The first, which we refer to as \linearhead, applies a linear head over the hidden representation of the final reasoning token:
\begin{equation*}
\text{(\linearhead)} \quad \readout (\qbf, \reasoning) = \sigma \brk1{ \inprodnoflex{\wbf}{\hbf_\theta (\qbf, \reasoning)} + b }
\text{\,,}
\end{equation*}
where $\hbf_\theta (\qbf, \reasoning) \in \R^d$ is the hidden representation of the final reasoning token, $\sigma$ is the sigmoid function, and $\phi = (\theta, \wbf, b)$ with $\wbf \in \R^d$ and $b \in \R$.
The second, which we refer to as \tokenprob, uses the probability that the language model assigns to the token $\mathtt{1}$ immediately after the reasoning tokens $\cbf$:
\begin{equation*}
\mathrlap{\text{(\tokenprob)}} \phantom{\text{(\linearhead)}} \quad \mathrlap{ \readout (\qbf, \reasoning) = \pi_\theta (\mathtt{1} | \qbf, \reasoning) \text{\,.} }
\phantom{ \readout (\qbf, \reasoning) = \sigma \brk1{ \inprodnoflex{\wbf}{\hbf_\theta (\qbf, \reasoning)} + b } \text{\,,} }
\end{equation*}
\tokenprob~has no additional readout parameters (\ie, $\phi = \theta$) and can be viewed as a special case of the RAIL method of \citet{lukasik2024regression} for producing numerical predictions from a language model.

\textbf{Numerical readouts add a gradient route that pushes the forecast toward the realized outcome.}
Under a numerical readout, the expected reward is given by $V (\phi; \qbf, z) = \EE\nolimits_{\reasoning \sim \pi_\theta (\cdot | \qbf)} \brk[s]{ - \brk{ \readout (\qbf, \reasoning) - z }^2 }$.
The gradient of this objective decomposes into two terms:
\be
\begin{split}
\nabla_\phi V (\phi; \qbf, z) = \underbrace{\raisebox{0pt}[\height][\dimexpr\depth+1pt\relax]{$\displaystyle \EE\nolimits_{\reasoning \sim \pi_\theta (\cdot | \qbf)} \brk[s]1{ - \brk1{ \readout (\qbf, \reasoning) - z }^2 \cdot \nabla_\theta \ln \pi_\theta (\reasoning | \qbf) } $}}_{=: \, \gtoken \text{\raisebox{-1pt}{ (\emph{token route})}}} \, + \, \underbrace{\raisebox{0pt}[\height][\dimexpr\depth+1pt\relax]{$\displaystyle \EE\nolimits_{\reasoning \sim \pi_\theta (\cdot | \qbf)} \brk[s]1{ 2 \brk1{ z - \readout (\qbf, \reasoning) } \cdot \nabla_\phi \readout (\qbf, \reasoning) } $}}_{=: \, \gnum \text{\raisebox{-1pt}{ (\emph{numerical route})}}}
\text{\,.}
\end{split}
\label{eq:readout_grad}
\ee
The \emph{token route} has the same form as the gradient under \sampleparse.
The \emph{numerical route}, on the other hand, directly pushes each forecast toward the realized outcome $z$, with a weight proportional to its distance.
In particular, unlike the token route, the numerical route provides a direction of improvement toward $z$ beyond the forecasts that the language model currently samples.
This suggests that numerical readouts may induce more effective learning dynamics than \sampleparse, and motivates our investigation of whether they improve the training of language model forecasters via RL.

	% THEORY: OPTIMIZATION BENEFITS OF NUMERICAL READOUTS
	\section{Theory: Numerical Readouts Avoid Flat Regions Encountered by Sample \& Parse}
\label{sec:theory}

We begin by formalizing a provable optimization benefit of numerical readouts: they avoid flat regions of the RL objective landscape that \sampleparse~encounters.

Language models are typically autoregressive.
That is, they generate an output $\obf = (o_1, \ldots, o_L) \in \vocab^L$ one token at a time, sampling each token from a softmax distribution over logits.
Formally, for a prompt $\xbf \in \vocab^*$: $\pi_\theta (\obf | \xbf) = \prod\nolimits_{l = 1}^L \pi_\theta (o_l | \xbf, \obf_{< l}) = \prod\nolimits_{l = 1}^L \smax \brk1{ f_\theta (\xbf, \obf_{< l}) }_{o_l}$,
% \[
% \pi_\theta (\obf | \xbf) = \prod\nolimits_{l = 1}^L \pi_\theta (o_l | \xbf, \obf_{< l}) = \prod\nolimits_{l = 1}^L \smax \brk1{ f_\theta (\xbf, \obf_{< l}) }_{o_l}
% \text{\,,}
% \]
where $\obf_{< l} := (o_1, \ldots, o_{l - 1})$ and $f_\theta : \vocab^* \to \R^{\abs{\vocab}}$ is a neural network that maps a token sequence to logits.
For such policies, the gradient of the expected reward is known to vanish when the reward variance under the policy is low, even if the expected reward is far from optimal \citep{razin2024vanishing,razin2025makes}.

\zcref{prop:num_readouts_avoid_flat_regions} below extends this result to forecasting with negative Brier score rewards, and shows that it separates \sampleparse~from numerical readouts.
Specifically, under \sampleparse, when the forecasts that the language model generates for a question have low variance, \zcref{prop:num_readouts_avoid_flat_regions} establishes that both the gradient and Hessian of the expected reward vanish, \ie, the objective landscape is flat.
By contrast, under a numerical readout, only the token route gradient component (\zcref{eq:readout_grad}) vanishes when the forecast variance is low; the numerical route component generally does not, as it pushes the forecast toward $z$ with a magnitude proportional to its distance from $z$.
Thus, when the model consistently generates roughly the same forecast for a question, policy gradient updates under \sampleparse~provide a weak signal for improvement, however poor the forecast is, whereas numerical readouts still provide a direction of improvement toward $z$.
Numerical readouts may therefore lead to faster optimization than \sampleparse, especially when the initial forecasts are concentrated yet inaccurate.

\begin{remark}
\label{remark:exact_grad_vanishes}
Common policy gradient methods, such as GRPO \citep{shao2024deepseekmath} and RLOO \citep{ahmadian2024back}, subtract from the reward of each sampled output the mean reward of a group of outputs sampled for the same prompt.
As a result, sample-based gradient estimates vanish when all sampled forecasts receive similar rewards.
It is worth emphasizing that \zcref{prop:num_readouts_avoid_flat_regions} establishes a stronger claim: low variability in forecasts can hinder optimization even in an idealized setting with access to the exact gradient of the expected reward, to which all outputs contribute and on which the baseline has no effect.
\end{remark}

\begin{proposition}[Informal]
\label{prop:num_readouts_avoid_flat_regions}
Let $\qbf$ be a question with resolution $z \in \{ 0, 1 \}$ and denote the variance of the forecast $\forecast \in [0, 1]$ generated using a language model $\pi_\theta$ by \smash{$\Var\nolimits_{\forecast \sim \pi_\theta (\cdot | \qbf)} \brk[s]{ \forecast } := \EE\nolimits_{\forecast \sim \pi_\theta (\cdot | \qbf)} \brk[s]1{ \brk1{ \forecast - \EE\nolimits_{\forecast' \sim \pi_\theta (\cdot | \qbf)} \brk[s]{ \forecast' } }^2 }$}, where $\forecast$ stands for $\textforecast$ under \sampleparse~and for $\readout (\qbf, \reasoning)$ under a numerical readout.
Then:
\begin{itemize}[leftmargin=5mm]
    \item \textbf{Sample \& Parse.} 
    The norms of $\nabla_\theta V (\theta; \qbf, z)$ and $ \nabla_\theta^2 V (\theta; \qbf, z)$ are $\OO \brk1{ \Var\nolimits_{(\reasoning, \ybf) \sim \pi_\theta (\cdot | \qbf)} \brk[s]{ \textforecast }^{1/2} }$.
    % \[
    %     \OO \brk1{ \Var\nolimits_{(\reasoning, \ybf) \sim \pi_\theta (\cdot | \qbf)} \brk[s]{ \textforecast }^{1/2} }
    %     \text{\,.}
    % \]

    \item \textbf{Numerical readout.} 
    The norm of the token route gradient component (\zcref{eq:readout_grad}) is $\norm*{ \gtoken } = \OO \brk1{ \Var\nolimits_{\reasoning \sim \pi_\theta (\cdot | \qbf)} \brk[s]{ \readout (\qbf, \reasoning) }^{1/2} }$,
    % \[
    % \norm*{ \gtoken } = \OO \brk1{ \Var\nolimits_{\reasoning \sim \pi_\theta (\cdot | \qbf)} \brk[s]{ \readout (\qbf, \reasoning) }^{1/2} }
    % \text{\,,}
    % \]
    whereas the numerical route gradient component satisfies:
    \[
    \gnum = 2 \brk1{ z - \EE\nolimits_{\reasoning \sim \pi_\theta (\cdot | \qbf)} \brk[s]{ \readout (\qbf, \reasoning) } } \cdot \EE\nolimits_{\reasoning \sim \pi_\theta (\cdot | \qbf)} \brk[s]*{ \nabla_\phi \readout (\qbf, \reasoning) } + \OO \brk1{ \Var\nolimits_{\reasoning \sim \pi_\theta (\cdot | \qbf)} \brk[s]{ \readout (\qbf, \reasoning) }^{1/2} }
    \text{\,.}
    \]
    Thus, if the forecast variance goes to zero while the expected forecast is far from the outcome $z$, the numerical route gradient component need not vanish.
\end{itemize}
\end{proposition}

See \zcref{app:proof:num_readouts_avoid_flat_regions} for the formal statement and proof of \zcref{prop:num_readouts_avoid_flat_regions}.

	% EXPERIMENTS COMPARING NUMERICAL READOUTS
	\section{Numerical Readouts Optimize Faster but Decouple Forecasts From Reasoning}
\label{sec:numerical_readouts_exps}

Motivated by the potential benefits of numerical readouts formalized in \zcref{sec:theory}, we now examine empirically whether they improve the training of language model forecasters via RL.
After describing the experimental setting (\zcref{sec:numerical_readouts_exps:setting}), we find that the answer is mixed (\zcref{sec:numerical_readouts_exps:results}).
Specifically, in accordance with \zcref{prop:num_readouts_avoid_flat_regions}, \linearhead~and \tokenprob~reduce the training Brier score much faster than \sampleparse, and they also attain a lower Brier score on held-out questions from a later time period.
However, these gains come at the cost of the forecast becoming inconsistent with the reasoning that precedes it, and of reduced robustness to slight shifts in the question distribution.

\subsection{Experimental Setting}
\label{sec:numerical_readouts_exps:setting}

Our experimental setup is based on that of \citet{turtel2026future}.
For brevity, we defer some experiments and implementation details to \zcref{app:experiments:further,app:experiments:details}, respectively.

\textbf{Data.}
In our main set of experiments, we use the Future-as-Label \citep{turtel2026future} dataset, which consists of binary forecasting questions generated automatically from news articles.
Each question comes with news articles published before its forecast date, which are included in the prompt as context for the forecast.
To ensure a separation in time between training and evaluation, we filter the training set so that all training questions resolve before the earliest forecast date of the held-out questions.
This leaves $4{,}250$ training questions.
The $500$ held-out questions are randomly split into $100$ validation questions and $400$ test questions.
To assess robustness to a shift in the question distribution, we additionally evaluate on $500$ questions sampled from the test set used in \citet{turtel2025outcome}, which consists of Polymarket questions, also accompanied by news articles, whose forecast dates are after the resolution dates of all training questions.

\textbf{Models and forecasting methods.}
We consider the Qwen3-8B and Qwen3-32B models \citep{yang2025qwen3}, using the three forecasting methods specified in \zcref{sec:prelim:sample_parse,sec:prelim:readouts}: \sampleparse, \linearhead, and \tokenprob.
All three methods share the same prompt, which instructs the model to reason step by step and end its output with a line consisting of ``\texttt{Answer:}'' followed by its forecasted probability (\zcref{fig:prompt_template}).
\sampleparse~extracts the forecast from the number that follows ``\texttt{Answer:}'' in this line.
For \linearhead~and \tokenprob, we treat the output up to and including the prefix ``\texttt{Answer:}'' of this line as the reasoning tokens $\reasoning$, so that the numerical forecast is computed immediately before the textual forecast and does not depend on it.
The linear head of \linearhead~is randomly initialized.

\textbf{Training.}
We train for two epochs using a variant of GRPO \citep{shao2024deepseekmath} that does not normalize rewards by their standard deviation, as this normalization can lead to miscalibrated forecasts \citep{turtel2025outcome,bereket2025uncalibrated,ye2026alphabet}.
For a question $\qbf$ with resolution $z$, the reward of a forecast $\forecast$ is its negative Brier score, with outputs that have an invalid format receiving a reward of $-1$:
\[
r (\qbf, z, \forecast) = \begin{cases}
- (\forecast - z)^2 & \text{if the answer format is valid,} \\
-1 & \text{otherwise,}
\end{cases}
\]
where $\forecast$ is the textual forecast $\textforecast$ under \sampleparse~and the numerical forecast $\readout (\qbf, \reasoning)$ under numerical readouts.
To reduce computational costs, we apply LoRA \citep{hu2022lora} with rank $256$, while also training the embedding and unembedding layers.
This choice is motivated by findings that, in RL, LoRA often performs on par with full fine-tuning \citep{schulman2025lora}.

\textbf{Evaluation.}
During evaluation, we sample one output per question.
When reporting results for a single checkpoint per run (as opposed to over the course of training), we use the checkpoint attaining the lowest Brier score on the validation questions, which we refer to as the selected checkpoint.
Unless stated otherwise, reported results are means over three random seeds, along with standard errors where relevant.
As a reference, we include in our results the Brier score of the \emph{base rate} predictor, which always forecasts the fraction of questions that resolve positively.

\subsection{Results}
\label{sec:numerical_readouts_exps:results}

\begin{figure*}[t]
    \vspace{0mm}
	\begin{center}
		\includegraphics[width=0.95\textwidth]{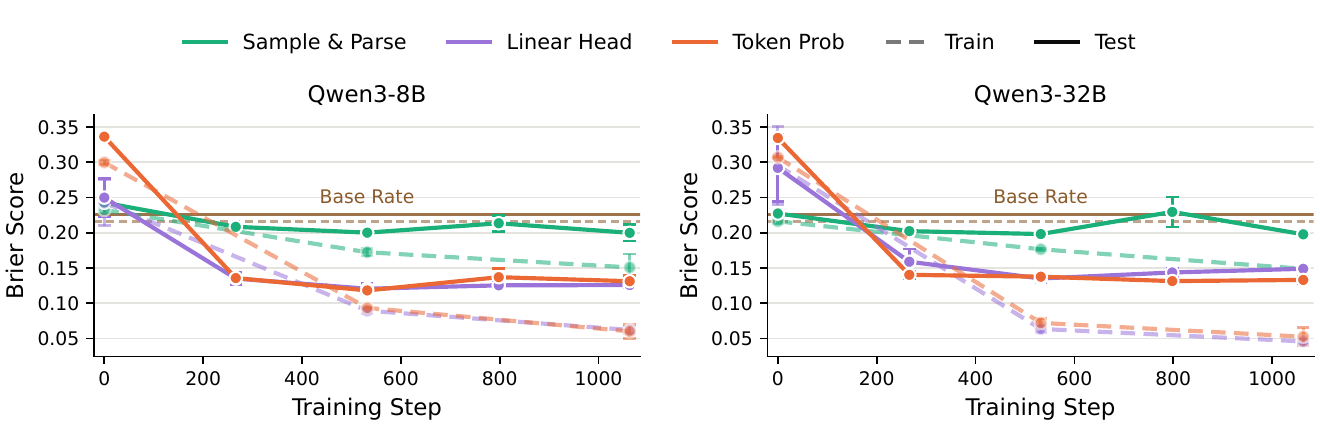}
	\end{center}
	\vspace{-3.5mm}
	\caption{
        \textbf{Numerical readouts optimize faster than \sampleparse~and generalize better in-distribution.}
        For Qwen3-8B (left) and Qwen3-32B (right), plotted is the Brier score (lower is better) throughout training with \sampleparse, \linearhead, and \tokenprob.
        With both models, \linearhead~and \tokenprob~reduce the training Brier score much faster than \sampleparse, which translates into a lower test Brier score.
    }
	\label{fig:brier_train_test_qwen3_main}
\end{figure*}

\begin{figure*}[t]
	\vspace{1mm}
	\begin{center}
		\includegraphics[width=0.8\textwidth]{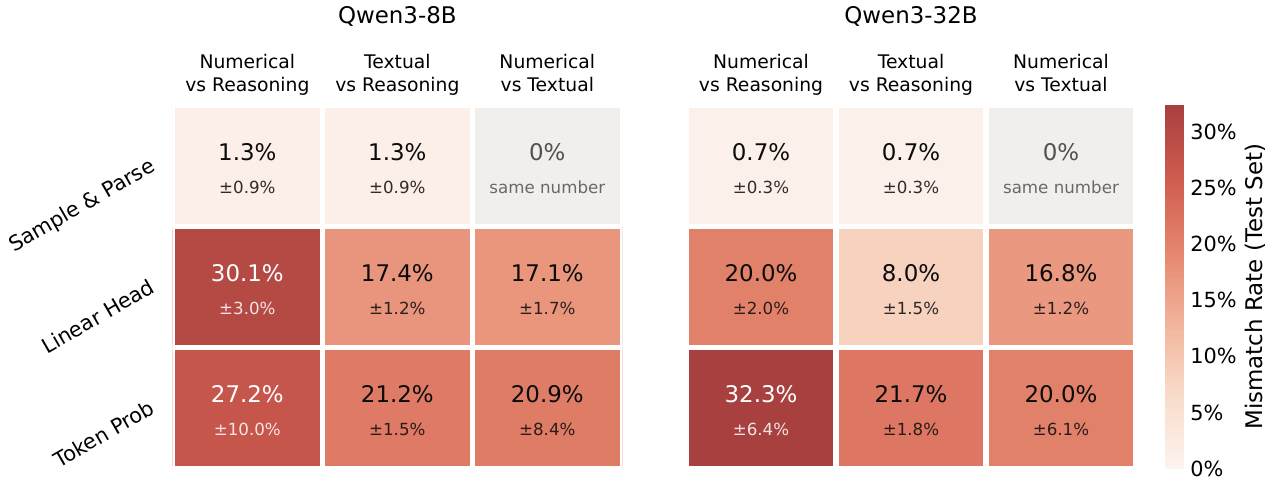}
	\end{center}
	\vspace{-3mm}
	\caption{
        \textbf{Numerical readouts suffer from mismatches between the reasoning and the forecasts.}
        For Qwen3-8B and Qwen3-32B, the percentage of test questions on which two of the following contradict each other: the numerical forecast, the reasoning, and the textual forecast (\ie, the probability that the language model writes after its reasoning).
        Note that, for \sampleparse, the numerical and textual forecasts are the same by construction.
        Contradictions with the reasoning are determined using a language model judge (as detailed in \zcref{app:experiments:details}).
    }
	\label{fig:consistency_mismatch_qwen3_main}
\end{figure*}

\textbf{Numerical readouts optimize faster than Sample \& Parse and generalize better in-distribution.}
As anticipated by our theory (\zcref{sec:theory}), \zcref{fig:brier_train_test_qwen3_main} shows that numerical readouts substantially accelerate optimization compared to \sampleparse.
With both Qwen3-8B and Qwen3-32B, \linearhead~and \tokenprob~reduce the training Brier score far more rapidly, reaching $0.046$--$0.062$ by the end of training, compared to roughly $0.15$ for \sampleparse.
In our setting, this faster optimization also carries over to the test set. Numerical readouts attain a substantially lower Brier score than always forecasting the base rate, whereas \sampleparse~improves upon it only modestly.

\textbf{However, numerical readouts suffer from mismatches between the reasoning and the forecasts.}
\zcref{fig:consistency_mismatch_qwen3_main} shows that, under numerical readouts, the forecast in many cases contradicts the reasoning that precedes it, which rarely occurs for \sampleparse.
We say that a forecast contradicts the reasoning if a language model judge, which reads the reasoning without seeing the forecast, classifies it as indicating that a positive resolution is more likely than not while the forecast is below $0.5$, or vice versa (see \zcref{app:experiments:details} for further details on how mismatches are computed).
Such mismatches can arise since nothing requires the numerical forecast to agree with the reasoning.
Mismatches also appear between the reasoning and the textual forecast, \ie, the probability that the language model writes after its reasoning, which under numerical readouts is still generated but not used as the forecast (\zcref{fig:readouts_illustration}), as well as between the numerical and textual forecasts.
These mismatches are undesirable, as in practice the reasoning is often needed to decide whether to trust a forecast and how to act on it (see \zcref{fig:mismatch_examples} in \zcref{app:experiments:further} for representative examples of such mismatches).

\begin{figure*}[t]
	% The plot and the tables are each centred within the taller one's height, so that the two
	% captions start level.
	\sbox{\figrowbox}{\includegraphics[width=0.47\textwidth]{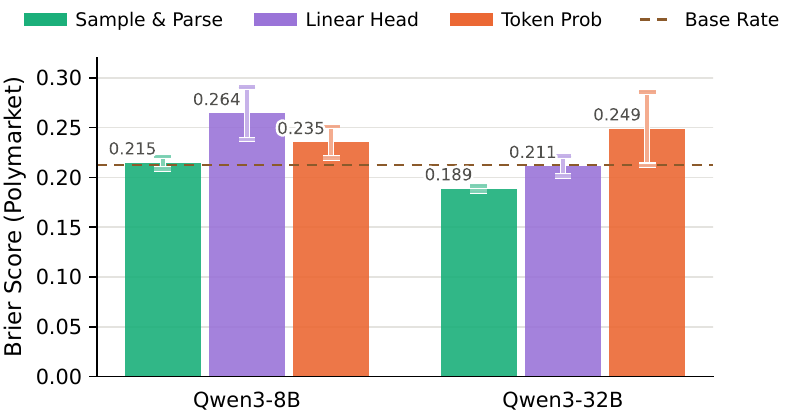}}
	\sbox{\tabrowbox}{\begin{minipage}{0.5\textwidth}\centering\fontsize{8.5}{11}\selectfont
		\setlength{\tabcolsep}{3pt}
		\begin{tabular}{llcc}
\toprule
 & & \multicolumn{2}{c}{Numerical Forecast Mismatch (\%)} \\
\cmidrule(lr){3-4}
Checkpoint & \makecell[l]{Head Init.} & vs Reasoning & vs Textual \\
\midrule
\multirow{2}{*}{\makecell[l]{Initial}} & Random & $43.6$ {\scriptsize $\pm 3.4$} & $45.5$ {\scriptsize $\pm 3.2$} \\
 & Warmstart & $0.7$ {\scriptsize $\pm 0.3$} & $1.7$ {\scriptsize $\pm 0.4$} \\
\midrule
\multirow{2}{*}{\makecell[l]{At Best\\Val. Step}} & Random & $30.1$ {\scriptsize $\pm 3.0$} & $17.1$ {\scriptsize $\pm 1.7$} \\
 & Warmstart & $21.3$ {\scriptsize $\pm 3.4$} & $11.5$ {\scriptsize $\pm 4.9$} \\
\bottomrule
\end{tabular}

	\end{minipage}}
	\setlength{\figrowheight}{\ht\figrowbox}
	\ifdim\dimexpr\ht\tabrowbox+\dp\tabrowbox\relax>\figrowheight
		\setlength{\figrowheight}{\dimexpr\ht\tabrowbox+\dp\tabrowbox\relax}
	\fi
	\begin{minipage}[t]{0.47\textwidth}
		\vspace{0pt}  % align the two minipages at their tops
		\centering
		\parbox[c][\figrowheight][c]{\linewidth}{\centering\usebox{\figrowbox}}
		\vspace{-2mm}
		\caption{
            \textbf{The gains of numerical readouts do not transfer to a differently curated forecasting dataset.}
            For Qwen3-8B and Qwen3-32B, plotted are the Brier scores (lower is better) on the Polymarket evaluation set.
            Despite their better test Brier score (\zcref{fig:brier_train_test_qwen3_main}), the numerical readouts perform worse than \sampleparse~on these questions.
            The horizontal brown line marks the base rate.
        }
		\label{fig:polymarket_brier_qwen3_main}
	\end{minipage}
	\hfill
	\begin{minipage}[t]{0.5\textwidth}
		\vspace{0pt}  % align the two minipages at their tops
		\centering
		\parbox[c][\figrowheight][c]{\linewidth}{\centering\usebox{\tabrowbox}}
		\vspace{-2mm}
		\captionof{table}{
            \textbf{Initializing \linearhead~to match the textual forecast does not prevent mismatches with the reasoning and textual forecast from emerging during training.}
            For Qwen3-8B, reported is the percentage of test questions on which the numerical forecast of \linearhead~contradicts the reasoning or the textual forecast (left and right columns, respectively; as in \zcref{fig:consistency_mismatch_qwen3_main}), with a randomly initialized head (Random) and with a head first trained to match the textual forecasts of the language model (Warmstart).
        }
		\label{tab:warm_start_mismatch_qwen3_8b}
	\end{minipage}
\end{figure*}

\textbf{Furthermore, the gains of numerical readouts may not transfer to a differently curated forecasting dataset.}
Beyond mismatches between the reasoning and the forecasts, we find that the in-distribution gains of numerical readouts are not robust to a slight shift in the question distribution.
On the additional evaluation set consisting of Polymarket questions (see \zcref{sec:numerical_readouts_exps:setting}), \linearhead~and \tokenprob~mostly attain a worse Brier score than always forecasting the base rate (\zcref{fig:polymarket_brier_qwen3_main}).
In contrast, \sampleparse~is on par with the base rate for Qwen3-8B and improves upon it for Qwen3-32B.

\textbf{Initializing \linearhead~to match the textual forecast does not prevent mismatches with the reasoning and textual forecast from emerging during training.}
A possible explanation for why, under numerical readouts, the numerical forecast often contradicts the reasoning and textual forecast is that these mismatches are already present at initialization.
To check whether this is the case, we warmstart the head of \linearhead~by fitting it, before RL training, to match the textual forecasts of the language model while keeping the language model frozen (see \zcref{app:experiments:details} for details).
As \zcref{tab:warm_start_mismatch_qwen3_8b} shows for Qwen3-8B, although the warmstarted head initially almost never contradicts the reasoning or the textual forecast, the mismatch rates increase substantially during training, approaching those of the randomly initialized head.
This suggests that the mismatches stem from RL training rather than from the initialization of the head.
\zcref{tab:warm_start_qwen3_8b} in \zcref{app:experiments:further} reports additional metrics, including the mean absolute difference between the numerical and textual forecasts, which warmstarting does not substantially reduce.

	% CONSISTENCY REGULARIZATION
	\section{Best of Both Worlds via Consistency Regularization}
\label{sec:consistency_reg}

In \zcref{sec:numerical_readouts_exps} we saw that numerical readouts improve the efficiency of learning, but at the cost of decoupling the forecast from the reasoning and of reduced robustness to slight shifts in the question distribution.
A natural question is whether one can retain the benefits of numerical readouts while mitigating these drawbacks.
In this section, focusing on \linearhead, we show that this is possible via a simple consistency regularization, which penalizes deviations between the numerical and textual forecasts (\zcref{sec:consistency_reg:reg,sec:consistency_reg:exps}).
Notably, with the regularization, even the textual forecast attains a lower test Brier score than \sampleparse.
An ablation study identifies that the key to this improvement, and the performance of \linearhead~more broadly, is the numerical route gradient that propagates to the language model (\zcref{sec:consistency_reg:ablation}).

\subsection{Consistency Regularization}
\label{sec:consistency_reg:reg}

Aiming for a simple approach that keeps the numerical forecast consistent with the reasoning, we consider adding a \emph{consistency regularization} term to the reward, which ties the numerical and textual forecasts.
Specifically, for a question $\qbf$ with resolution $z$, the language model samples reasoning tokens followed by a textual forecast, $(\reasoning, \ybf) \sim \pi_\theta (\cdot | \qbf)$, from which $\textforecast$ is parsed.
For a \emph{consistency coefficient} $\lambda_c \in [0, 1]$, the consistency-regularized reward is a convex combination of the negative Brier score of the numerical forecast and the negative squared difference between the numerical and textual forecasts:
\be
r_{\lambda_c} \brk1{ \qbf, z, \readout (\qbf, \reasoning), \textforecast } := - (1 - \lambda_c) \cdot \brk1{ \readout (\qbf, \reasoning) - z }^2 - \lambda_c \cdot \brk1{ \readout (\qbf, \reasoning) - \textforecast }^2
\text{\,,}
\label{eq:consistency_reward}
\ee
where $\readout (\qbf, \reasoning)$ is the numerical forecast produced by \linearhead~(\zcref{sec:prelim:readouts}).
We then maximize the expected reward with $r_{\lambda_c}$ in place of the negative Brier reward.
Setting $\lambda_c = 0$ recovers the negative Brier reward, while increasing $\lambda_c$ shifts weight from the Brier score of the numerical forecast to the consistency between the numerical and textual forecasts.

Replacing the reward with $r_{\lambda_c}$ preserves the decomposition of the gradient into a token route and a numerical route (\zcref{eq:readout_grad}), but changes both routes.
In the token route, the log probability gradient of the reasoning and textual forecast, $\nabla_\theta \ln \pi_\theta (\reasoning, \ybf | \qbf)$, is now weighted by $r_{\lambda_c}$.
Accordingly, the token route promotes outputs whose numerical forecast is both close to the realized outcome and not far from the textual forecast.
By contrast, without regularization the textual forecast does not affect the reward under \linearhead, so the token route provides no signal regarding the probability that it states.
In the numerical route, the gradient $\nabla_\phi \readout (\qbf, \reasoning)$ of each numerical forecast is now weighted by $2 \brk1{ (1 - \lambda_c) z + \lambda_c \textforecast - \readout (\qbf, \reasoning) }$ instead of $2 \brk1{ z - \readout (\qbf, \reasoning) }$.
That is, each numerical forecast is pushed toward a weighted combination of the realized outcome and the textual forecast, rather than toward the realized outcome alone.

\subsection{Regularized Numerical Readouts Accelerate Learning While Maintaining Consistent Reasoning}
\label{sec:consistency_reg:exps}

We use the same experimental setting detailed in \zcref{sec:numerical_readouts_exps:setting}, except that the negative Brier score reward is replaced with the consistency-regularized reward $r_{\lambda_c}$ (\zcref{eq:consistency_reward}).\footnote{
    As before, outputs with an invalid answer format receive a reward of $-1$.
}
To examine how the consistency coefficient trades off the Brier score of the numerical forecast against its consistency with the textual forecast and reasoning, we train with different values of $\lambda_c$, where $\lambda_c = 0$ corresponds to the negative Brier reward used in \zcref{sec:numerical_readouts_exps}.
For conciseness, we include in this section experiments with Qwen3-32B and defer analogous experiments with Qwen3-8B to \zcref{app:experiments:further:consistency_reg}.

\begin{figure*}[t]
	\begin{center}
		\includegraphics[width=\textwidth]{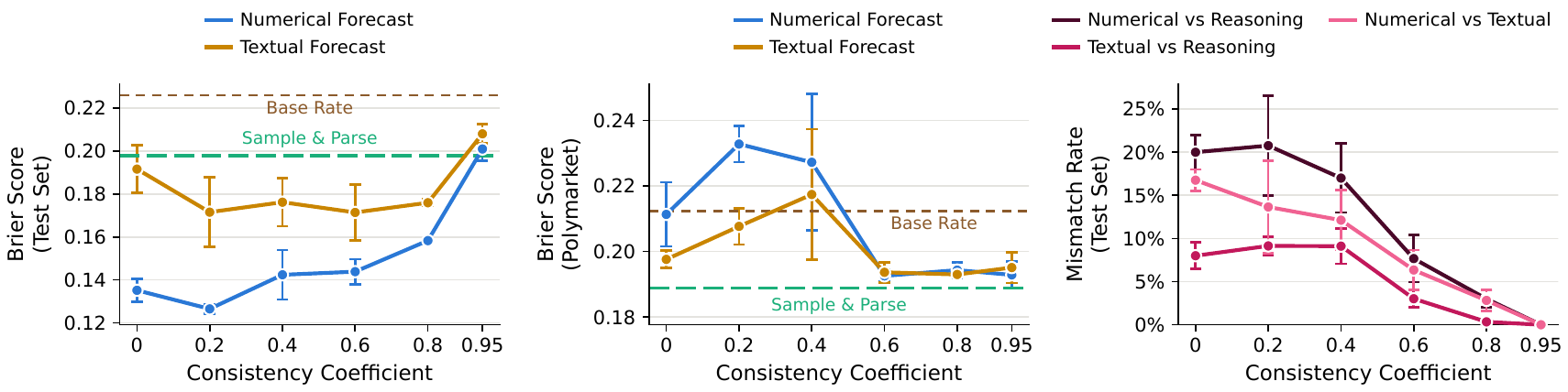}
	\end{center}
	\vspace{-3mm}
	\caption{
        \textbf{Consistency regularization enables achieving numerical and textual forecasts that substantially outperform \sampleparse~while remaining consistent with the reasoning.}
        For Qwen3-32B trained with \linearhead~and the consistency-regularized reward $r_{\lambda_c}$ (\zcref{eq:consistency_reward}), plotted against the consistency coefficient $\lambda_c$ are the Brier scores (lower is better) of the numerical and textual forecasts on the test set (left) and the Polymarket questions (middle), and the percentage of test questions on which two of the numerical forecast, reasoning, and textual forecast contradict each other (right).
        Increasing $\lambda_c$ trades off the Brier score of the numerical forecast for consistency.
        With $\lambda_c = 0.8$, both the numerical and textual forecasts substantially outperform \sampleparse~on the test set, are roughly on par with it on the Polymarket questions, and almost never contradict each other or the reasoning.
        Contradictions with the reasoning are determined by a language model judge, as in \zcref{fig:consistency_mismatch_qwen3_main}.
    }
	\label{fig:consistency_sweep_qwen3_32b}
\end{figure*}

\textbf{Consistency regularization yields numerical and textual forecasts that substantially outperform \sampleparse~while remaining consistent with the reasoning.}
As \zcref{fig:consistency_sweep_qwen3_32b} shows, increasing $\lambda_c$ trades off the Brier score of the numerical forecast for consistency between the forecasts and the reasoning.
Nonetheless, there exist consistency coefficients for which the forecasts retain much of the improvement in Brier score over \sampleparse~while remaining consistent with the reasoning.
In particular, with $\lambda_c = 0.8$, not only the numerical forecast, but also the textual forecast attains a substantially lower test Brier score than \sampleparse, while the two almost never contradict each other or the reasoning.
Furthermore, on the Polymarket questions, they are roughly on par with \sampleparse~and improve upon the base rate, whereas without regularization the numerical forecast is no better than the base rate.

\subsection{Why Do Numerical Readouts Also Effectively Improve the Textual Forecast?}
\label{sec:consistency_reg:ablation}

On the face of it, one might expect consistency regularization to merely keep the numerical forecast close to the textual forecast, which in turn improves no more than it does under \sampleparse.
Yet, with $\lambda_c = 0.8$, the textual forecast substantially outperforms \sampleparse~(\zcref{fig:consistency_sweep_qwen3_32b,fig:consistency_sweep_qwen3_8b}).
To identify what drives this improvement, we ablate the gradient routes of \linearhead~(\zcref{eq:readout_grad}) for Qwen3-8B with $\lambda_c = 0.8$: we either stop the numerical route at the linear head so that it does not reach the language model, remove the token route, or freeze the linear head at its random initialization.

\begin{table}[t]
	\caption{
        \textbf{Updating the language model with the numerical route gradient is the main driver behind the improvement of both the textual and numerical forecasts.}
        For Qwen3-8B trained with \linearhead~and the consistency-regularized reward $r_{\lambda_c}$ (\zcref{eq:consistency_reward}) with $\lambda_c = 0.8$, reported are the test Brier scores (lower is better) of the numerical and textual forecasts.
        Below the original method, each row applies a single change to its gradient routes (\zcref{eq:readout_grad}): stopping the numerical route at the linear head so that it does not reach the language model (No Numerical Route), removing the token route (No Token Route), or freezing the linear head at its random initialization (Frozen Head).
    }
	\vspace{-1mm}
	\begin{center}
		\small
		\renewcommand{\arraystretch}{1.2}
		\begin{tabular}{lcc}
\toprule
 & \multicolumn{2}{c}{Test Brier {\scriptsize (Base Rate $0.226$)}} \\
\cmidrule(lr){2-3}
\linearhead~with $\lambda_c = 0.8$ & Numerical & Textual \\
\midrule
Original & $0.155$ {\scriptsize $\pm 0.005$} & $0.176$ {\scriptsize $\pm 0.005$} \\
No Numerical Route & $0.219$ {\scriptsize $\pm 0.002$} & $0.234$ {\scriptsize $\pm 0.007$} \\
No Token Route & $0.176$ {\scriptsize $\pm 0.004$} & $0.205$ {\scriptsize $\pm 0.003$} \\
Frozen Head & $0.169$ {\scriptsize $\pm 0.010$} & $0.196$ {\scriptsize $\pm 0.019$} \\
\bottomrule
\end{tabular}

	\end{center}
	\label{tab:gradient_route_ablations_qwen3_8b}
\end{table}

\textbf{Updating the language model with the numerical route gradient is the main driver behind the improvement of both the textual and numerical forecasts.}
As \zcref{tab:gradient_route_ablations_qwen3_8b} shows, stopping the numerical route at the linear head degrades both forecasts the most, rendering them worse than \sampleparse.
Removing the token route also degrades both forecasts, but to a lesser extent.
Furthermore, freezing the linear head has a relatively mild impact on forecasting performance, indicating that the effectiveness of \linearhead~largely stems from the numerical route training the language model rather than from fitting the linear head.
Taken together, these results highlight that the numerical route gradient is primarily responsible for the improvement in the textual (and numerical) forecast, despite affecting it only indirectly.
% Namely, unlike the token route, the numerical route does not include terms that depend on the gradient of the log probability of the textual forecast tokens (\zcref{eq:readout_grad}); it influences the textual forecast only through updating the hidden representations of the language model.
Yet, the mechanism by which this update improves the textual forecast remains an interesting open question.

	% RELATED WORK
	\section{Related Work}
\label{sec:related}

\textbf{Judgmental forecasting with language models.}
Forecasting has long been studied through statistical models that extrapolate quantitative time series \citep{box1970time,hyndman2021forecasting}.
In contrast, \emph{judgmental forecasting}, which is the focus of this work, concerns assigning probabilities to the outcomes of future events, \eg, in geopolitics or economics, based on incomplete and often qualitative information \citep{tetlock2016superforecasting}.
Alongside benchmarks for evaluating language models on such questions \citep{zou2022forecasting,karger2025forecastbench,yang2025llm}, prior work found that general-purpose language models, when augmented with retrieval or aggregated across models, approach the accuracy of human crowd forecasts \citep{halawi2024approaching,schoenegger2024wisdom}.

\textbf{RL for training language model forecasters.}
Motivated by the success of RL in domains such as mathematical reasoning and coding \citep{lambert2024tulu,guo2025deepseek}, recent work trains language model forecasters via RL on resolved questions, using a proper scoring rule of the forecast as reward \citep{turtel2025outcome,chandak2025scaling,turtel2026future,turtel2026proper,ye2026alphabet}.
In all of these works, the forecast is parsed from text that the language model generates, \ie, it is obtained through \sampleparse.
Our work examines whether one can improve upon this standard approach by instead producing the forecast through a differentiable numerical readout.

\textbf{Producing numerical predictions with language models.}
Beyond forecasting, a line of work studies how to obtain numerical predictions from language models in regression tasks, where sampling a number as text ignores the numerical structure of the target.
\citet{lukasik2024regression} proposed RAIL, which fixes a predetermined set of numerical tokens and uses the probability-weighted sum of their values as the prediction.
Since this prediction is a differentiable function of the model parameters, RAIL is a form of numerical readout, of which \tokenprob~(\zcref{sec:prelim:readouts}) is a special case.
For supervised fine-tuning, \citet{lukasik2025better} applied a squared error loss to this prediction, and \citet{zausinger2025regress} proposed losses on number tokens based on an $L_p$ norm or the Wasserstein distance between the numerical values of the predicted and target tokens.

Most related to our work is \citet{zhang2026real}, which trained language model judges via RL with a RAIL-based readout of the score.
They noted that, beyond the standard policy gradient over reasoning trajectories, the resulting gradient includes a component that directly pushes the predicted score toward the label, \ie, the numerical route in \zcref{eq:readout_grad}.
We explore the potential of numerical readouts for training language model forecasters via RL.
Aside from the different domain, our theory formalizes an optimization benefit of numerical readouts that goes beyond \citet{zhang2026real}: they can avoid flat regions of the RL objective landscape that \sampleparse~encounters (\zcref{sec:theory}).
Furthermore, we identify pitfalls of numerical readouts that \citet{zhang2026real} did not examine, namely, inconsistency between the forecast and the reasoning and reduced robustness to shifts in the question distribution, and show that a simple consistency regularization can keep the forecast consistent with the reasoning and roughly on par with \sampleparse~under the shift in question distribution, while retaining much of the improvement in Brier score on held-out questions (\zcref{sec:consistency_reg}).

\textbf{Policy gradient optimization.}
Lastly, our theory relates to analyses of pitfalls in policy gradient optimization.
For policies that produce probabilities over outputs via the softmax function, such as language models, it is known that the gradient vanishes when the policy is nearly deterministic \citep{ahmed2019understanding,schaul2019ray,hennes2019neural,mei2020global,agarwal2021theory,garg2022alternate} and, more generally, whenever the reward variance under the policy is low \citep{razin2024vanishing,razin2025makes}.
As a result, policy gradient optimization can get stuck on suboptimal outputs \citep{mei2020escaping,li2021softmax,shang2026errors}.
As discussed in \zcref{sec:theory}, \zcref{prop:num_readouts_avoid_flat_regions} extends the results of \citet{razin2024vanishing,razin2025makes} to forecasting with negative Brier score rewards.
Specifically, it shows that, under \sampleparse, flat regions of the objective landscape arise whenever the generated forecasts have low variance, regardless of how far they are from the realized outcome.
By contrast, under a numerical readout, low forecast variance alone does not force the numerical route gradient component to vanish, even when all sampled outputs yield the same (possibly inaccurate) forecast.

	% CONCLUSION
	\section{Conclusion}
\label{sec:conclusion}

We studied whether numerical readouts, which compute the forecast as a differentiable function of the model parameters rather than parsing it from sampled text, make training language model forecasters via RL more effective.
We proved that numerical readouts avoid flat regions of the RL objective landscape that \sampleparse~encounters, and demonstrated empirically that they can substantially accelerate learning.
However, our experiments also revealed drawbacks of using numerical readouts: the forecast often contradicts the reasoning that precedes it, and improvements in Brier score do not always transfer to a differently curated set of questions.
We then explored whether it is possible to retain the benefits of numerical readouts while mitigating these drawbacks.
We found that a simple consistency regularization achieves this, keeping the forecasts consistent with the reasoning and roughly as robust as \sampleparse, while retaining much of the improvement in learning efficiency.

More broadly, RL is increasingly used to train language models for tasks whose outputs are not naturally expressed as text, such as probabilistic forecasts \citep{turtel2025outcome,chandak2025scaling,turtel2026future,turtel2026proper,scott2026forecasting,ye2026alphabet} and scores of language model judges \citep{zhang2026real}.
In such tasks, parsing the output from sampled text limits RL updates to reweighting sampled outputs.
Our results highlight both the promise of dedicated differentiable readouts for providing a more direct learning signal in such tasks and the pitfalls that must be addressed to realize it.

\subsection{Limitations and Future Work}
\label{sec:limitations_and_future_work}

\textbf{Additional methods for maintaining consistency between the forecast and reasoning.}
The consistency regularization we experimented with in \zcref{sec:consistency_reg} for keeping the numerical forecast consistent with the reasoning is arguably one of the most straightforward approaches for doing so, and it already works well in our setting.
Nonetheless, it trades off some of the improvement in the Brier score of the numerical forecast for consistency (\zcref{fig:consistency_sweep_qwen3_32b}).
Developing methods that maintain consistency at a smaller cost in Brier score is a valuable direction for future work.

\textbf{At what model and data scale do robust forecasting skills emerge?}
Despite the improvements that numerical readouts bring on training and held-out test questions (\zcref{fig:brier_train_test_qwen3_main}), none of the methods we considered substantially improved upon the base rate predictor on a differently curated set of questions (\zcref{fig:polymarket_brier_qwen3_main}).
It therefore remains unclear at what data and model scales RL enables learning robust forecasting skills that transfer across distributions of forecasting questions.

\textbf{Richer forecasting environments.}
We considered language models that forecast the outcomes of binary questions based on prefetched context.
More complex settings may require the language model to gather relevant information by itself while operating within a harness and to forecast other types of outcomes, such as numerical, date, categorical, or open-ended ones.
Using numerical readouts in such settings requires designing differentiable methods for producing distributions over the corresponding outcome spaces, and it remains to be seen whether their benefits and pitfalls carry over.

	% % ACKNOWLEDGMENTS
	% \ifdefined\NEURIPS
	% 	\begin{ack}
	% 		\input{ack}
	% 	\end{ack}
	% \else
	% 	\newcommand{\ack}{\input{ack}}
	% \fi
	% \ifdefined\TMLR
	% 	\ifdefined\TMLRPREPRINT
	% 		\subsubsection*{Acknowledgments}
	% 		\ack
	% 	\else
	% 		\ifdefined\CAMREADY
	% 			\subsubsection*{Acknowledgments}
	% 			\ack
	% 		\fi
	% 	\fi
	% \else
	% 	\ifdefined\ARXIV
	% 		\section*{Acknowledgements}
	% 		\ack
	% 	\else
	% 		\ifdefined\COLT
	% 			\acks{\ack}
	% 		\else
	% 			\ifdefined\CAMREADY
	% 				\ifdefined\ICLR
	% 					\newcommand*{\subsuback}{}
	% 				\fi
	% 				\ifdefined\NEURIPS
	% 					% DO NOTHING - HANDLED EARLIER
	% 				\else
	% 					\section*{Acknowledgements}
	% 					\ack
	% 				\fi
	% 			\fi
	% 		\fi
	% 	\fi
	% \fi

	% Authors
	\section*{Authors}
	Noam Razin, Leon Agmon-Nacht, Zachary Chase Lipton, and Ido Ben-Shaul.

	% REFERENCES
	\section*{References}
	{\small
		\ifdefined\ICML
			\bibliographystyle{icml2021}
		\else
			\ifdefined\TMLR
				\bibliographystyle{tmlr}
			\else
				\bibliographystyle{plainnat}
			\fi
		\fi
		\bibliography{refs}
	}

	% APPENDIXES
	\clearpage
	\appendix
	
% Uncomment below for ICML appendix with two columns
%	\onecolumn
	
	% ENDNOTES
	\ifdefined\ENABLEENDNOTES
		\theendnotes
	\fi
	
	% TABLE OF CONTENTS FOR APPENDIX
%	{
%		\hypersetup{hidelinks}
%		\tableofcontents
%	}

	% Add Appendix sections here using \input

	% DEFERRED PROOFS
	\section{Formal Statement and Proof of \zcref{prop:num_readouts_avoid_flat_regions}}
\label{app:proof:num_readouts_avoid_flat_regions}

In this appendix, we provide the formal statement of \zcref{prop:num_readouts_avoid_flat_regions} and its proof.
Throughout, we denote by $\Y$ the set of outputs that can be sampled from the language model, \ie, of $(\reasoning, \ybf)$ under \sampleparse~and of $\reasoning$ under a numerical readout, by $\abs{\obf}$ the length of an output $\obf \in \Y$, and by $L := \max\nolimits_{\obf \in \Y} \abs{\obf}$ the maximal output length.
As in \zcref{sec:theory}, the language model $\pi_\theta$ is autoregressive: for a prompt $\xbf \in \vocab^*$ and output $\obf \in \Y$, it holds that $\pi_\theta (\obf | \xbf) = \prod\nolimits_{l = 1}^{\abs{\obf}} \smax \brk1{ f_\theta (\xbf, \obf_{< l}) }_{o_l}$, where $f_\theta : \vocab^* \to \R^{\abs{\vocab}}$ maps a token sequence to logits.
We assume that $f_\theta$ is twice differentiable with respect to $\theta$.

\begin{proposition}[Formal statement of \zcref{prop:num_readouts_avoid_flat_regions}]
\label{prop:num_readouts_avoid_flat_regions_formal}
Let $\qbf$ be a question with resolution $z \in \{ 0, 1 \}$.
Denote $\gamma := \max\nolimits_{\hbf \in \vocab^* : \abs{\hbf} < L} \norm{ \nabla_\theta f_\theta (\qbf, \hbf) }$ and $\beta := \max\nolimits_{\hbf \in \vocab^* : \abs{\hbf} < L, v \in \vocab} \norm{ \nabla^2_\theta f_\theta (\qbf, \hbf)_v }$, where $\nabla_\theta f_\theta (\qbf, \hbf)$ is the Jacobian of $f_\theta (\qbf, \hbf)$ with respect to $\theta$, $\nabla^2_\theta f_\theta (\qbf, \hbf)_v$ is the Hessian of its $v$'th entry, and $\norm{\cdot}$ denotes the Euclidean norm for vectors and the spectral norm for matrices.
Then, the following hold.
\begin{itemize}[leftmargin=5mm]
    \item \textbf{Sample \& Parse.}
    The gradient and Hessian of the expected reward satisfy:
    \[
    \begin{aligned}
    \norm{ \nabla_\theta V (\theta; \qbf, z) } & \leq 2 \sqrt{2} \gamma L \cdot \Var\nolimits_{(\reasoning, \ybf) \sim \pi_\theta (\cdot | \qbf)} \brk[s]{ \textforecast }^{1/2}
    \text{\,,} \\
    \norm{ \nabla_\theta^2 V (\theta; \qbf, z) } & \leq 4L \brk1{ (L + 1) \gamma^2 + \beta } \cdot \Var\nolimits_{(\reasoning, \ybf) \sim \pi_\theta (\cdot | \qbf)} \brk[s]{ \textforecast }^{1/2}
    \text{\,.}
    \end{aligned}
    \]

    \item \textbf{Numerical readout.}
    Let the token route and numerical route gradient components (\zcref{eq:readout_grad}) be:
    \[
    \begin{aligned}
    \gtoken & := \EE\nolimits_{\reasoning \sim \pi_\theta (\cdot | \qbf)} \brk[s]*{ - \brk1{ \readout (\qbf, \reasoning) - z }^2 \cdot \nabla_\theta \ln \pi_\theta (\reasoning | \qbf) }
    \text{\,,} \\
    \gnum & := \EE\nolimits_{\reasoning \sim \pi_\theta (\cdot | \qbf)} \brk[s]*{ 2 \brk1{ z - \readout (\qbf, \reasoning) } \cdot \nabla_\phi \readout (\qbf, \reasoning) }
    \text{\,,}
    \end{aligned}
    \]
    respectively.
    Then, $\norm{ \gtoken } \leq 2 \sqrt{2} \gamma L \cdot \Var\nolimits_{\reasoning \sim \pi_\theta (\cdot | \qbf)} \brk[s]{ \readout (\qbf, \reasoning) }^{1/2}$, while:
    \[
    \begin{aligned}
    \gnum & = 2 \brk1{ z - \EE\nolimits_{\reasoning \sim \pi_\theta (\cdot | \qbf)} \brk[s]{ \readout (\qbf, \reasoning) } } \cdot \EE\nolimits_{\reasoning \sim \pi_\theta (\cdot | \qbf)} \brk[s]{ \nabla_\phi \readout (\qbf, \reasoning) } \\
    & \quad - 2 \EE\nolimits_{\reasoning \sim \pi_\theta (\cdot | \qbf)} \brk[s]2{ \brk1{ \readout (\qbf, \reasoning) - \EE\nolimits_{\reasoning' \sim \pi_\theta (\cdot | \qbf)} \brk[s]{ \readout (\qbf, \reasoning') } } \cdot \nabla_\phi \readout (\qbf, \reasoning) }
    \text{\,.}
    \end{aligned}
    \]
    The Euclidean norm of the second term on the right-hand side is at most $2 G \cdot \Var\nolimits_{\reasoning \sim \pi_\theta (\cdot | \qbf)} \brk[s]{ \readout (\qbf, \reasoning) }^{1/2}$, with $G := \max\nolimits_{\reasoning \in \Y} \norm{ \nabla_\phi \readout (\qbf, \reasoning) }$, whereas the first term need not vanish as the forecast variance goes to zero.
\end{itemize}
\end{proposition}

Note that the bounds on the gradient and Hessian under \sampleparse~and on $\gtoken$ do not depend on $z$, and so they vanish as the forecast variance goes to zero, regardless of how far the forecasts are from the realized outcome.
By contrast, $\gnum$ converges to $2 \brk{ z - \EE\nolimits_{\reasoning \sim \pi_\theta (\cdot | \qbf)} \brk[s]{ \readout (\qbf, \reasoning) } } \cdot \EE\nolimits_{\reasoning \sim \pi_\theta (\cdot | \qbf)} \brk[s]{ \nabla_\phi \readout (\qbf, \reasoning) }$ when the forecast variance goes to zero, which is non-zero unless the expected forecast is equal to $z$ or the expected gradient of the readout is zero.

The proof of \zcref{prop:num_readouts_avoid_flat_regions_formal} relies on two auxiliary lemmas, which we establish first.
\zcref{lem:sampling_route_bound} bounds the gradient and Hessian of the expected value of a function of the language model output (\eg, a reward) by the standard deviation of that function.
In the proof of \zcref{prop:num_readouts_avoid_flat_regions_formal}, it is used to bound the gradient and Hessian under \sampleparse~and the token route gradient component $\gtoken$.

\begin{lemma}
\label{lem:sampling_route_bound}
Let $U : \Y \to \R$ be a function that does not depend on $\theta$, and let $\qbf$, $\gamma$, and $\beta$ be as in \zcref{prop:num_readouts_avoid_flat_regions_formal}.
Then:
\[
\begin{aligned}
\norm*{ \nabla_\theta \EE\nolimits_{\obf \sim \pi_\theta (\cdot | \qbf)} \brk[s]{ U (\obf) } } & \leq \sqrt{2} \gamma L \cdot \Var\nolimits_{\obf \sim \pi_\theta (\cdot | \qbf)} \brk[s]{ U (\obf) }^{1/2}
\text{\,,} \\
\norm*{ \nabla_\theta^2 \EE\nolimits_{\obf \sim \pi_\theta (\cdot | \qbf)} \brk[s]{ U (\obf) } } & \leq 2L \brk1{ (L + 1) \gamma^2 + \beta } \cdot \Var\nolimits_{\obf \sim \pi_\theta (\cdot | \qbf)} \brk[s]{ U (\obf) }^{1/2}
\text{\,.}
\end{aligned}
\]
\end{lemma}

\begin{proof}
Since $U$ does not depend on $\theta$, the gradient and Hessian of $\EE\nolimits_{\obf \sim \pi_\theta (\cdot | \qbf)} [ U (\obf) ] = \sum\nolimits_{\obf \in \Y} \pi_\theta (\obf | \qbf) U (\obf)$ are determined by those of $\pi_\theta (\obf | \qbf)$, which satisfy, for any $\obf \in \Y$:
\[
\begin{split}
\nabla_\theta \pi_\theta (\obf | \qbf) & = \pi_\theta (\obf | \qbf) \nabla_\theta \ln \pi_\theta (\obf | \qbf)
\text{\,,} \\
\nabla_\theta^2 \pi_\theta (\obf | \qbf) & = \pi_\theta (\obf | \qbf) \brk1{ \nabla_\theta \ln \pi_\theta (\obf | \qbf) \nabla_\theta \ln \pi_\theta (\obf | \qbf)^\top + \nabla^2_\theta \ln \pi_\theta (\obf | \qbf) }
\text{\,.}
\end{split}
\]
Thus:
\[
\begin{aligned}
\nabla_\theta \EE\nolimits_{\obf \sim \pi_\theta (\cdot | \qbf)} [ U (\obf) ] & = \EE\nolimits_{\obf \sim \pi_\theta (\cdot | \qbf)} \brk[s]1{ U (\obf) \nabla_\theta \ln \pi_\theta (\obf | \qbf) }
\text{\,,} \\
\nabla^2_\theta \EE\nolimits_{\obf \sim \pi_\theta (\cdot | \qbf)} [ U (\obf) ] & = \EE\nolimits_{\obf \sim \pi_\theta (\cdot | \qbf)} \brk[s]1{ U (\obf) \brk1{ \nabla_\theta \ln \pi_\theta (\obf | \qbf) \nabla_\theta \ln \pi_\theta (\obf | \qbf)^\top + \nabla^2_\theta \ln \pi_\theta (\obf | \qbf) } }
\text{\,.}
\end{aligned}
\]
Moreover, since $\sum\nolimits_{\obf \in \Y} \pi_\theta (\obf | \qbf) = 1$ for all $\theta$, differentiating it once and twice using the same identities yields:
\[
\begin{split}
\EE\nolimits_{\obf \sim \pi_\theta (\cdot | \qbf)} \brk[s]{ \nabla_\theta \ln \pi_\theta (\obf | \qbf) } = \0 ~~,~~
\EE\nolimits_{\obf \sim \pi_\theta (\cdot | \qbf)} \brk[s]1{ \nabla_\theta \ln \pi_\theta (\obf | \qbf) \nabla_\theta \ln \pi_\theta (\obf | \qbf)^\top + \nabla^2_\theta \ln \pi_\theta (\obf | \qbf) } & = 0
\text{\,.}
\end{split}
\]
Consequently, subtracting the baseline $\EE\nolimits_{\obf \sim \pi_\theta (\cdot | \qbf)} [ U (\obf) ]$ from $U (\obf)$ inside the expectations does not change them, \ie:
\be
\begin{aligned}
\nabla_\theta \EE\nolimits_{\obf \sim \pi_\theta (\cdot | \qbf)} [ U (\obf) ] & = \EE\nolimits_{\obf \sim \pi_\theta (\cdot | \qbf)} \brk[s]2{ \brk1{ U (\obf) - \EE\nolimits_{\obf' \sim \pi_\theta (\cdot | \qbf)} [ U (\obf') ] } \nabla_\theta \ln \pi_\theta (\obf | \qbf) }
\text{\,,} \\
\nabla^2_\theta \EE\nolimits_{\obf \sim \pi_\theta (\cdot | \qbf)} [ U (\obf) ] & = \EE\nolimits_{\obf \sim \pi_\theta (\cdot | \qbf)} \Bigl[ \brk1{ U (\obf) - \EE\nolimits_{\obf' \sim \pi_\theta (\cdot | \qbf)} [ U (\obf') ] }
\\ & \hspace{22mm} \brk1{ \nabla_\theta \ln \pi_\theta (\obf | \qbf) \nabla_\theta \ln \pi_\theta (\obf | \qbf)^\top + \nabla^2_\theta \ln \pi_\theta (\obf | \qbf) } \Bigr]
\text{\,.}
\end{aligned}
\label{eq:sampling_route_grad_hessian}
\ee

We now bound the Euclidean norm of $\nabla_\theta \ln \pi_\theta (\obf | \qbf)$ and the spectral norm of $\nabla_\theta \ln \pi_\theta (\obf | \qbf) \nabla_\theta \ln \pi_\theta (\obf | \qbf)^\top + \nabla^2_\theta \ln \pi_\theta (\obf | \qbf)$.
For any $\lambdabf \in \R^{\abs{\vocab}}$ and $v \in \vocab$, denoting by $\ebf_v \in \R^{\abs{\vocab}}$ the standard basis vector corresponding to $v$, the gradient and Hessian of $\ln \smax (\lambdabf)_v$ with respect to $\lambdabf$ are:
\[
\begin{split}
\nabla_\lambdabf \ln \smax (\lambdabf)_v & = \ebf_v - \smax (\lambdabf)
\text{\,,} \\
\nabla^2_\lambdabf \ln \smax (\lambdabf)_v & = - \brk1{ \diag (\smax (\lambdabf)) - \smax (\lambdabf) \smax (\lambdabf)^\top }
\text{\,.}
\end{split}
\]
Thus, since $\ln \pi_\theta (\obf | \qbf) = \sum\nolimits_{l = 1}^{\abs{\obf}} \ln \smax (f_\theta (\qbf, \obf_{< l}))_{o_l}$ and $\smax (f_\theta (\qbf, \obf_{< l})) = \pi_\theta (\cdot | \qbf, \obf_{< l})$, where we view the next-token distribution $\pi_\theta (\cdot | \qbf, \obf_{< l})$ as a vector in $\R^{\abs{\vocab}}$, the chain rule gives:
\[
\begin{aligned}
\nabla_\theta \ln \pi_\theta (\obf | \qbf) & = \sum\nolimits_{l = 1}^{\abs{\obf}} \nabla_\theta f_\theta (\qbf, \obf_{< l})^\top \brk1{ \ebf_{o_l} - \pi_\theta (\cdot | \qbf, \obf_{< l}) }
\text{\,,} \\
\nabla^2_\theta \ln \pi_\theta (\obf | \qbf) & = - \sum\nolimits_{l = 1}^{\abs{\obf}} \nabla_\theta f_\theta (\qbf, \obf_{< l})^\top \brk1{ \diag (\pi_\theta (\cdot | \qbf, \obf_{< l})) - \pi_\theta (\cdot | \qbf, \obf_{< l}) \pi_\theta (\cdot | \qbf, \obf_{< l})^\top } \nabla_\theta f_\theta (\qbf, \obf_{< l}) \\
& \quad + \sum\nolimits_{l = 1}^{\abs{\obf}} \sum\nolimits_{v \in \vocab} \brk1{ \ebf_{o_l} - \pi_\theta (\cdot | \qbf, \obf_{< l}) }_v \nabla^2_\theta f_\theta (\qbf, \obf_{< l})_v
\text{\,.}
\end{aligned}
\]
For any probability vector $\pbf \in \R^{\abs{\vocab}}$ and $v \in \vocab$, we have $\norm{ \ebf_v - \pbf }^2 = (1 - p_v)^2 + \sum\nolimits_{v' \neq v} p_{v'}^2 \leq 2 (1 - p_v)^2 \leq 2$ and $\norm{ \ebf_v - \pbf }_1 = 2 (1 - p_v) \leq 2$.
Furthermore, $\diag (\pbf) - \pbf \pbf^\top$ is positive semidefinite, since for any $\ubf \in \R^{\abs{\vocab}}$:
\[
\ubf^\top \brk1{ \diag (\pbf) - \pbf \pbf^\top } \ubf = \sum\nolimits_{v \in \vocab} p_v u_v^2 - \brk2{ \sum\nolimits_{v \in \vocab} p_v u_v }^2 \geq 0
\text{\,,}
\]
where the inequality follows from Jensen's inequality applied to the convex function $x \mapsto x^2$.
Thus, by the Gershgorin circle theorem, the spectral norm of $\diag (\pbf) - \pbf \pbf^\top$ is at most $\max_v 2 p_v (1 - p_v) \leq 1 / 2$.
Combined with the triangle inequality and the definitions of $\gamma$ and $\beta$, this implies that $\norm{ \nabla_\theta \ln \pi_\theta (\obf | \qbf) } \leq \sqrt{2} \gamma \abs{\obf} \leq \sqrt{2} \gamma L$ and $\norm{ \nabla^2_\theta \ln \pi_\theta (\obf | \qbf) } \leq \abs{\obf} \brk{ \gamma^2 / 2 + 2 \beta } \leq L \brk{ \gamma^2 / 2 + 2 \beta }$.
Consequently, the spectral norm of $\nabla_\theta \ln \pi_\theta (\obf | \qbf) \nabla_\theta \ln \pi_\theta (\obf | \qbf)^\top + \nabla^2_\theta \ln \pi_\theta (\obf | \qbf)$ is at most:
\[
\norm{ \nabla_\theta \ln \pi_\theta (\obf | \qbf) }^2 + \norm{ \nabla^2_\theta \ln \pi_\theta (\obf | \qbf) } \leq 2 \gamma^2 L^2 + L \brk{ \gamma^2 / 2 + 2 \beta } \leq 2L \brk1{ (L + 1) \gamma^2 + \beta }
\text{\,.}
\]

Going back to \zcref{eq:sampling_route_grad_hessian}, by the triangle inequality and the bounds above:
\[
\begin{aligned}
\norm*{ \nabla_\theta \EE\nolimits_{\obf \sim \pi_\theta (\cdot | \qbf)} [ U (\obf) ] } & \leq \sqrt{2} \gamma L \cdot \EE\nolimits_{\obf \sim \pi_\theta (\cdot | \qbf)} \brk[s]2{ \abs1{ U (\obf) - \EE\nolimits_{\obf' \sim \pi_\theta (\cdot | \qbf)} [ U (\obf') ] } }
\text{\,,} \\
\norm*{ \nabla^2_\theta \EE\nolimits_{\obf \sim \pi_\theta (\cdot | \qbf)} [ U (\obf) ] } & \leq 2L \brk1{ (L + 1) \gamma^2 + \beta } \cdot \EE\nolimits_{\obf \sim \pi_\theta (\cdot | \qbf)} \brk[s]2{ \abs1{ U (\obf) - \EE\nolimits_{\obf' \sim \pi_\theta (\cdot | \qbf)} [ U (\obf') ] } }
\text{\,.}
\end{aligned}
\]
Applying Jensen's inequality, which gives $\EE\nolimits_{\obf \sim \pi_\theta (\cdot | \qbf)} [ \abs{ U (\obf) - \EE\nolimits_{\obf' \sim \pi_\theta (\cdot | \qbf)} [ U (\obf') ] } ] \leq \Var\nolimits_{\obf \sim \pi_\theta (\cdot | \qbf)} [ U (\obf) ]^{1/2}$, concludes the proof.
\end{proof}

\zcref{lem:brier_var_bound} shows that the variance of the negative Brier reward is at most four times the variance of the forecast.
Combined with \zcref{lem:sampling_route_bound}, it allows translating bounds in terms of the reward variance into bounds in terms of the forecast variance.

\begin{lemma}
\label{lem:brier_var_bound}
For any random variable $P$ taking values in $[0, 1]$ and any $z \in \{ 0, 1 \}$, it holds that $\Var \brk[s]{ - (P - z)^2 } \leq 4 \Var [P]$.
\end{lemma}

\begin{proof}
For any $p, p' \in [0, 1]$, we have $\abs{ (p - z)^2 - (p' - z)^2 } = \abs{ p - p' } \cdot \abs{ p + p' - 2z } \leq 2 \abs{ p - p' }$, since $z \in \{0, 1\}$.
Let $P'$ be an independent copy of $P$.
Since the variance of a random variable is half the expected squared difference between two independent copies of it, we obtain:
\[
\Var \brk[s]{ - (P - z)^2 } = \frac{1}{2} \EE \brk[s]1{ \brk1{ (P - z)^2 - (P' - z)^2 }^2 } \leq 2 \EE \brk[s]1{ (P - P')^2 } = 4 \Var [P]
\text{\,.}
\]
\end{proof}

\medskip

\begin{proof}[Proof of \zcref{prop:num_readouts_avoid_flat_regions_formal}]
We now use \zcref{lem:sampling_route_bound,lem:brier_var_bound} to establish \zcref{prop:num_readouts_avoid_flat_regions_formal}.

\textbf{Sample \& Parse.}
Under \sampleparse, $V (\theta; \qbf, z)$ is the expectation of the reward $- (\textforecast - z)^2$ over $(\reasoning, \ybf) \sim \pi_\theta (\cdot | \qbf)$, where $\textforecast$ is the forecast parsed from $\ybf$.
Since this reward is a function of $(\reasoning, \ybf)$ that does not depend on $\theta$, \zcref{lem:sampling_route_bound} implies that the Euclidean norm of the gradient and the spectral norm of the Hessian are at most $\sqrt{2} \gamma L$ and $2L \brk{ (L + 1) \gamma^2 + \beta }$ times $\Var\nolimits_{(\reasoning, \ybf) \sim \pi_\theta (\cdot | \qbf)} [ - (\textforecast - z)^2 ]^{1/2}$, respectively.
By \zcref{lem:brier_var_bound}, $\Var\nolimits_{(\reasoning, \ybf) \sim \pi_\theta (\cdot | \qbf)} [ - (\textforecast - z)^2 ]^{1/2} \leq 2 \Var\nolimits_{(\reasoning, \ybf) \sim \pi_\theta (\cdot | \qbf)} [ \textforecast ]^{1/2}$, and so the bounds follow.

\textbf{Numerical readout.}
The token route gradient component $\gtoken$ is the gradient of $\EE\nolimits_{\reasoning \sim \pi_\theta (\cdot | \qbf)} [ - (\readout (\qbf, \reasoning) - z)^2 ]$ with respect to $\theta$ when the reward $- (\readout (\qbf, \reasoning) - z)^2$ is held fixed, \ie, when only the distribution of $\reasoning$ is differentiated.
Thus, its bound follows from \zcref{lem:sampling_route_bound,lem:brier_var_bound} as for \sampleparse.
As for $\gnum$, adding and subtracting $2 \EE\nolimits_{\reasoning \sim \pi_\theta (\cdot | \qbf)} [ \readout (\qbf, \reasoning) ] \cdot \EE\nolimits_{\reasoning \sim \pi_\theta (\cdot | \qbf)} [ \nabla_\phi \readout (\qbf, \reasoning) ]$, we may write:
\[
\begin{aligned}
\gnum & = 2 \brk1{ z - \EE\nolimits_{\reasoning \sim \pi_\theta (\cdot | \qbf)} [ \readout (\qbf, \reasoning) ] } \cdot \EE\nolimits_{\reasoning \sim \pi_\theta (\cdot | \qbf)} \brk[s]{ \nabla_\phi \readout (\qbf, \reasoning) } \\
& \quad - 2 \EE\nolimits_{\reasoning \sim \pi_\theta (\cdot | \qbf)} \brk[s]2{ \brk1{ \readout (\qbf, \reasoning) - \EE\nolimits_{\reasoning' \sim \pi_\theta (\cdot | \qbf)} [ \readout (\qbf, \reasoning') ] } \cdot \nabla_\phi \readout (\qbf, \reasoning) }
\text{\,.}
\end{aligned}
\]
By the triangle inequality, the definition of $G$, and Jensen's inequality, the Euclidean norm of the second term on the right-hand side is at most:
\[
2 G \cdot \EE\nolimits_{\reasoning \sim \pi_\theta (\cdot | \qbf)} \brk[s]2{ \abs1{ \readout (\qbf, \reasoning) - \EE\nolimits_{\reasoning' \sim \pi_\theta (\cdot | \qbf)} [ \readout (\qbf, \reasoning') ] } } \leq 2G \cdot \Var\nolimits_{\reasoning \sim \pi_\theta (\cdot | \qbf)} [ \readout (\qbf, \reasoning) ]^{1/2}
\text{\,.}
\]

Lastly, we show that the gradient of the expected reward need not vanish when the forecast variance is zero.
Consider \linearhead~(\zcref{sec:prelim:readouts}) with $\wbf = \0$ and $b = 0$.
Then, we have $\readout (\qbf, \reasoning) = \sigma (0) = 1/2$ for all $\reasoning$, and so the forecast variance is zero.
Since the bias $b$ is a readout parameter, it does not affect the distribution of $\reasoning$, and so $\gtoken$ has no component along $b$.
Thus, the partial derivative of $V (\phi; \qbf, z)$ with respect to $b$ is equal to the corresponding coordinate of $\gnum$:
\[
\frac{ \partial V (\phi; \qbf, z) }{ \partial b } = \EE\nolimits_{\reasoning \sim \pi_\theta (\cdot | \qbf)} \brk[s]2{ 2 \brk1{ z - \readout (\qbf, \reasoning) } \cdot \frac{ \partial \readout (\qbf, \reasoning) }{ \partial b } } = 2 \brk*{ z - \frac{1}{2} } \cdot \sigma (0) \brk1{ 1 - \sigma (0) } = \frac{2z - 1}{4}
\text{\,,}
\]
where we used $\partial \readout (\qbf, \reasoning) / \partial b = \sigma' (0) = \sigma (0) (1 - \sigma (0))$.
Since $z \in \{ 0, 1 \}$, this partial derivative is equal to $\pm 1/4$, and so $\nabla_\phi V (\phi; \qbf, z) \neq \0$.
\end{proof}

	% DEFERRED EXPERIMENTS AND DETAILS
	\section{Additional Experiments}
\label{app:experiments:further}

\subsection{Additional Experiments for \zcref{sec:numerical_readouts_exps}}
\label{app:experiments:further:readouts}

\begin{figure*}[t]
	\begin{center}
		\includegraphics[width=0.95\textwidth]{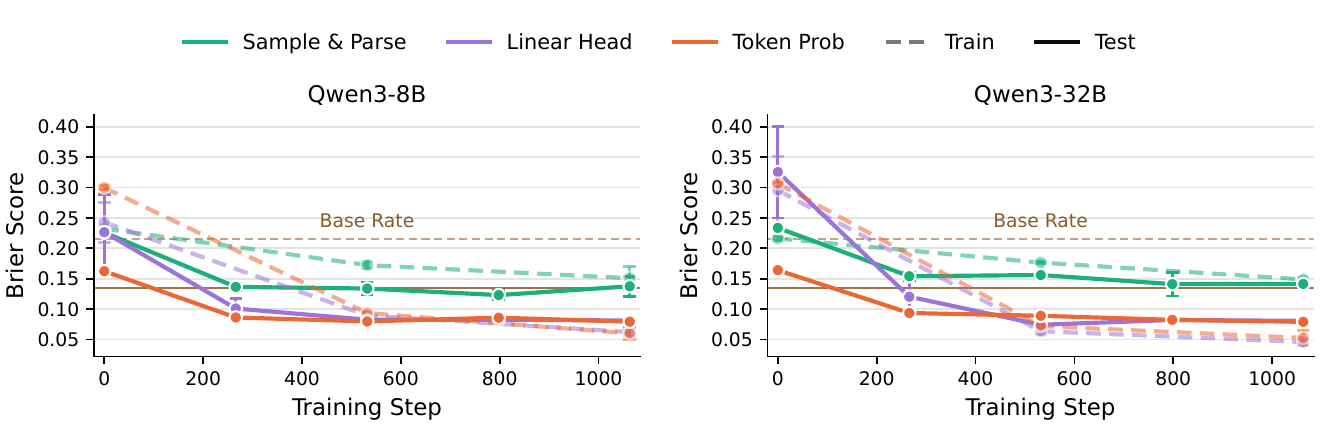}
	\end{center}
	\vspace{-3.5mm}
	\caption{
		For the experiments of \zcref{fig:brier_train_test_qwen3_main}, plotted is the Brier score (lower is better) throughout training, with test results reported on a filtered test set.
		This test set includes only the $237$ held-out questions (validation and test) that close after March 31, 2025, the knowledge cutoff of Qwen3 reported by model hosting services such as OpenRouter.
		The trends are analogous to those in \zcref{fig:brier_train_test_qwen3_main}.
		Horizontal lines mark the base rate, whose test Brier score is lower than in \zcref{fig:brier_train_test_qwen3_main} since held-out questions that close later more often resolve negatively.
	}
	\label{fig:brier_train_test_qwen3_resolution_split}
\end{figure*}

\textbf{Evaluating on a filtered test set that ensures all questions close after the knowledge cutoff of Qwen3.}
Model hosting services such as OpenRouter report March 31, 2025 as the knowledge cutoff of the Qwen3 models.\footnote{
    See, \eg, \url{https://openrouter.ai/qwen/qwen3-8b} and \url{https://openrouter.ai/qwen/qwen3-32b}.
}
In the setting of \citet{turtel2026future}, which we adopt for our main experiments, $263$ of the $500$ held-out questions close on or before this date (see \zcref{app:experiments:details} for the exact dates spanned by the held-out questions).
Since Qwen3 may know the outcomes of questions that resolve before its knowledge cutoff, we additionally report results on a test set consisting of the $237$ held-out questions that close after this date.
The training runs are the same as in the main experiments; only the questions used for reporting test results differ.
\zcref{fig:brier_train_test_qwen3_resolution_split} reports the counterpart of \zcref{fig:brier_train_test_qwen3_main} with these test questions.
The trends are analogous to those of the main experiments.
Namely, \linearhead~and \tokenprob~reduce the training Brier score much faster than \sampleparse, which translates into a lower test Brier score.
This indicates that the comparison of forecasting methods in the main experiments, which follow the setting of \citet{turtel2026future}, is not driven by held-out questions that close on or before the reported knowledge cutoff of Qwen3.
% We note that the Brier score of always forecasting the base rate is lower on this test set than on the original one, since held-out questions that close later, \ie, further from their forecast date, more often resolve negatively.

\textbf{Brier scores at initialization, at the selected checkpoint, and at the end of training.}
\zcref{tab:brier_train_test_qwen3} reports the Brier scores underlying \zcref{fig:brier_train_test_qwen3_main}, on the training subset and test set, for both Qwen3-8B and Qwen3-32B.
In addition to the scores at initialization and at the end of training, it includes the test Brier score at the checkpoint with lowest validation Brier score (\zcref{tab:best_val_steps_qwen3} lists these checkpoints for each run).
Similarly, \zcref{tab:polymarket_brier_qwen3} reports the Brier scores on the Polymarket questions underlying \zcref{fig:polymarket_brier_qwen3_main}, at initialization, at the checkpoint with lowest validation Brier score, and at the end of training.

\begin{figure}[t]
	\begin{center}
		\includegraphics[width=0.45\textwidth]{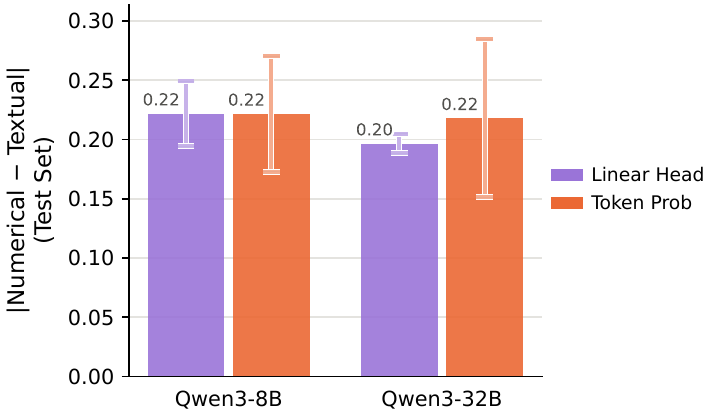}
	\end{center}
	\vspace{-3mm}
	\caption{
		\textbf{Under numerical readouts, the numerical and textual forecasts differ substantially on average.}
		Supplementing the mismatch rates in \zcref{fig:consistency_mismatch_qwen3_main}, which only account for whether the numerical and textual forecasts fall on different sides of $0.5$, plotted is the mean absolute difference between the numerical and textual forecasts on the test set, for \linearhead~and \tokenprob~with Qwen3-8B and Qwen3-32B.
		% The mean is taken over outputs that contain a valid textual forecast.
		% For \sampleparse, the numerical and textual forecasts are the same by construction, so it is omitted.
	}
	\label{fig:numerical_textual_gap_qwen3}
\end{figure}

\textbf{Magnitude of mismatch between numerical and textual forecasts.}
Complementing the mismatch rates in \zcref{fig:consistency_mismatch_qwen3_main}, which only account for whether the numerical and textual forecasts fall on different sides of $0.5$, \zcref{fig:numerical_textual_gap_qwen3} reports the mean absolute difference between them.
The gap is large: for both numerical readouts and both models, the numerical and textual forecasts differ by about $0.2$ on average, even though both are produced after the same reasoning.

\textbf{Examples of mismatches between the reasoning and the forecasts.}
\zcref{fig:mismatch_examples} presents outputs of \linearhead~with Qwen3-32B exhibiting contradictions between the numerical forecast, textual forecast, and the reasoning.

\textbf{Warmstart initialization of the linear head.}
For Qwen3-8B, \zcref{tab:warm_start_mismatch_qwen3_8b} in \zcref{sec:numerical_readouts_exps} compares \linearhead~with a randomly initialized head and with a warmstarted head only in terms of the rates at which the numerical forecast contradicts the reasoning and the textual forecast, at initialization and at the checkpoint with lowest validation Brier score.
\zcref{tab:warm_start_qwen3_8b} supplements it with further metrics for the same runs and checkpoints: the Brier scores on the test set and the Polymarket evaluation set, the rate at which the textual forecast contradicts the reasoning, and the mean absolute difference between the numerical and textual forecasts.
At the selected checkpoint (with lowest validation Brier score), warmstarting leaves the Brier scores largely unchanged, both on the test set ($0.113$ compared to $0.120$ with a randomly initialized head) and on the Polymarket evaluation set ($0.256$ compared to $0.264$).
In particular, under both head initializations, \linearhead~remains worse than always forecasting the base rate on the Polymarket questions ($0.212$; \zcref{tab:polymarket_brier_qwen3}), so warmstarting does not address the lack of robustness to a shift in the question distribution (\zcref{fig:polymarket_brier_qwen3_main}).
Similarly, warmstarting does not prevent the textual forecast from contradicting the reasoning: under both head initializations, the rate at which it does so increases from near zero at initialization\footnote{
    At initialization, the outputs, and thus the textual forecasts, are generated by the same language model under both head initializations.
    The difference between the corresponding rates at which the textual forecast contradicts the reasoning ($0.0\%$ and $0.7\%$) thus stems only from randomness in the sampled outputs and in the judge.
}
to $10.8\%$ at the selected checkpoint with a warmstarted head.
Lastly, although the forecast of the warmstarted head differs from the textual forecast by only $0.034$ on average at initialization, this difference grows to $0.171$ at the selected checkpoint, only modestly smaller than the $0.222$ obtained with a randomly initialized head.

\subsection{Additional Experiments for \zcref{sec:consistency_reg}}
\label{app:experiments:further:consistency_reg}

\textbf{Consistency regularization with Qwen3-8B.}
\zcref{fig:consistency_sweep_qwen3_8b} reports, for Qwen3-8B, the counterpart of \zcref{fig:consistency_sweep_qwen3_32b}.
As with Qwen3-32B (\zcref{sec:consistency_reg:exps}), increasing $\lambda_c$ trades off the Brier score of the numerical forecast for consistency between the forecasts and the reasoning.
In particular, with $\lambda_c = 0.8$, both the numerical and textual forecasts attain a substantially lower test Brier score than \sampleparse, while almost never contradicting each other or the reasoning.
However, unlike with Qwen3-32B, on the Polymarket questions they remain worse than \sampleparse, despite improving over $\lambda_c = 0$.
We note, though, that this limited generalization beyond the training distribution of questions is not solely due to the pitfalls of numerical readouts, as suggested by the weak performance of \sampleparse~on these questions (for Qwen3-8B).

\section{Additional Implementation Details}
\label{app:experiments:details}

In this appendix, we provide implementation details omitted from the main text and \zcref{app:experiments:further}.

\textbf{Datasets.}
We use the Future-as-Label training dataset released by \citet{turtel2026future}.\footnote{
    \url{https://huggingface.co/datasets/LightningRodLabs/future-as-label-paper-training-dataset}.
}
Its training split contains $5{,}265$ questions with forecast dates between July 1, 2024 and February 5, 2025, and its test split, which we use as our held-out questions, contains $500$ questions with forecast dates between February 5 and February 28, 2025.
To prevent the outcomes of held-out questions from being implicitly learned during training, we discard the $1{,}015$ training questions that close on or after February 5, 2025, leaving $4{,}250$ training questions, with forecast dates between July 1, 2024 and February 1, 2025 and close dates at most February 4, 2025.
The held-out questions close between February 7 and November 22, 2025.
The fraction of questions resolving positively is $39.8\%$ in the training set and $35.0\%$ in the held-out set.
Each question is accompanied by summaries of news articles published before its forecast date ($8.6$ on average for training questions and $9.0$ for held-out questions), ordered by the relevance score provided in the dataset; we include all of them in the prompt without truncation.
The held-out questions are split into $100$ validation questions and $400$ test questions uniformly at random, using the same split for all runs.

The Polymarket questions are taken from the test set released by \citet{turtel2025outcome},\footnote{
    \url{https://huggingface.co/datasets/LightningRodLabs/outcome-rl-test-dataset}.
}
which consists of $1{,}265$ questions about Polymarket markets, accompanied by summaries of $7.2$ news articles on average.
Their forecast dates are between February 14 and March 3, 2025, \ie, after the close dates of all training questions, and their close dates are at most March 3, 2025.
We evaluate on $500$ of them, sampled uniformly at random once and shared by all runs, of which $30.6\%$ resolve positively.

\textbf{Prompt.}
For each question, the prompt contains the question, its resolution criteria, its forecast date, and its accompanying news articles, formatted according to the template in \zcref{fig:prompt_template} and passed to the language model as a user message using the chat template of Qwen3 with thinking enabled.

\begin{figure}[t]
\begin{promptbox}{Forecasting prompt}
\begin{verbatim}
You are a calibrated forecaster. The question below is about something that is not yet
decided as of the forecast date. Your job is to predict how it will resolve.

The evidence below was gathered as-of the forecast date. It describes the state of the
world at that date, and is not expected to report the resolution, because the resolution
has not happened yet. Read it for what has been announced, scheduled, filed, started or
ruled out, then reason forward from there using your own knowledge of how such situations
usually go — base rates for similar cases, how long these processes take, who has the
incentive and the ability to act.

Two things follow. Evidence that does not mention the event happening is NOT evidence that
it will not happen: an outcome due after the forecast date is missing from the evidence by
construction, so treat silence as uninformative rather than as a NO. And do not assume any
knowledge of what actually happened after the forecast date — forecast from that date's
vantage point.

Weigh source credibility and recency. Where the evidence is thin or conflicting, stay near
the base rate rather than overcommitting to either end.

QUESTION: {question}
RESOLUTION CRITERIA: {resolution criteria}
FORECAST DATE: {forecast date}

EVIDENCE
[{article id}] {article title} ({article publication date})

{article summary}
...

Decide strictly according to the RESOLUTION CRITERIA. Reason step by step, then finish
your reply with a single final line in exactly this form:
Answer: <probability>

where <probability> is a decimal between 0 and 1 — for example, a line reading
"Answer: 0.73". Write nothing after that line.
\end{verbatim}
\end{promptbox}
\vspace{-2mm}
\caption{
    Prompt template shared by all forecasting methods.
    Fields in braces are filled in per question, and the evidence block lists the news articles accompanying the question as context for the forecast.
}
\label{fig:prompt_template}
\end{figure}

\textbf{Forecasting methods.}
All methods sample the full output, including the textual forecast, and read the forecast from the last line of the output that begins with the prefix ``\texttt{Answer:}''.
Under \sampleparse, the forecast is the number following this prefix, after skipping any whitespace and a single opening bracket (``\texttt{<}'', ``\texttt{[}'', or ``\texttt{(}''), so that, \eg, ``\texttt{Answer: <0.45>}'' yields the forecast $0.45$.
An output has an invalid answer format if it does not contain the prefix or if the number is missing or outside $[0, 1]$.

\linearhead~and \tokenprob~are computed at the last token of the prefix ``\texttt{Answer:}'' and any whitespace and opening bracket following it, \ie, the position at which the language model predicts the first token of the textual forecast.
\linearhead~applies a linear head followed by a sigmoid to the hidden representation of this token after the final normalization layer.
The head weights are initialized from a zero-mean Gaussian with standard deviation $0.01$ and the bias is initialized at zero; the head is trained in full (it is not part of the LoRA adapters).
\tokenprob~is the probability that the language model assigns to the token \texttt{1} at this position, normalized over the entire vocabulary.
% Note that since the prompt asks for a decimal probability, which begins with the token \texttt{0} unless it equals $1$, the language model initially places nearly all of its probability mass at this position on the token \texttt{0}.
% Thus, \tokenprob~initially forecasts probabilities close to zero, and its initial Brier score is close to the fraction of questions that resolve positively (\eg, $0.336$ and $0.334$ for Qwen3-8B and Qwen3-32B, respectively, on the test set, of which $34.5\%$ of the questions resolve positively; \zcref{tab:brier_train_test_qwen3}).
Under both numerical readouts, the tokens of the textual forecast are sampled and trained on like any other output token, with advantages computed from the reward of the numerical forecast.

\textbf{RL training.}
Our implementation is based on the asynchronous GRPO trainer of TRL (version 1.10.0) \citep{vonwerra2020trl}, with outputs generated by a vLLM server \citep{kwon2023efficient}.
The policy weights are synchronized to the vLLM server after every optimizer step, and outputs may be sampled from a policy that lags the current one by up to four optimizer steps; we do not apply an importance sampling correction for this lag, and rewards and advantages are computed under the current policy.
Each optimizer step uses $8$ questions and $16$ sampled outputs per question, sampled at temperature $1$ without top-$p$ or top-$k$ truncation, with a maximum of $4{,}096$ output tokens.
Advantages are the rewards minus the mean reward over the $16$ outputs sampled for the same question, the policy gradient estimate is aggregated at the token level \citep{yu2025dapo}, and no KL regularization is used.
We train LoRA adapters \citep{hu2022lora} of rank $256$ on all linear layers, with $\alpha = 16$ and rank-stabilized scaling \citep{kalajdzievski2023rank}, together with the embedding and unembedding layers, which are trained in full.
Optimization is performed with AdamW at a constant learning rate of $10^{-5}$, without warmup or weight decay, and with gradient norm clipping at $1$.
Training runs for two epochs over the $4{,}250$ training questions, \ie, $1{,}063$ optimizer steps.

\textbf{Evaluation.}
The validation, test, and Polymarket questions are evaluated at initialization and after every quarter of training, \ie, at steps $0$, $266$, $532$, $798$, and $1{,}063$, and a fixed subset of $200$ training questions, sampled uniformly at random once and shared by all runs, is evaluated at initialization and at the end of each epoch.
We refer to this subset as the training subset; $31.5\%$ of its questions resolve positively, compared to $39.8\%$ for the full training set.
Each evaluation samples one output per question at temperature $1$, and the Brier score is averaged over all questions of the evaluation set, with a forecast of $0.5$ assigned to outputs with an invalid answer format.
By contrast, the rates of mismatches between the reasoning and the forecasts are computed over a fixed sample of $100$ test questions, as detailed below.
The selected checkpoint of a run is the evaluated step with the lowest Brier score on the validation questions, with ties broken in favor of the earlier step (\zcref{tab:best_val_steps_qwen3}).
The base rate predictor of an evaluation set forecasts the fraction $\bar{z}$ of its questions that resolve positively, and thus attains a Brier score of $\bar{z} (1 - \bar{z})$, which is the lowest Brier score attainable by a constant forecast on that set.
% Consequently, the base rate Brier score of the training subset ($0.216$; \zcref{tab:brier_train_test_qwen3}) differs from that of the full training set ($0.240$).
% Note that, since it uses the outcomes of the evaluation set, the base rate predictor serves as a reference rather than as a forecasting method that can be applied in practice.

\textbf{Language model judge for consistency with the reasoning.}
To determine the stance of the reasoning (\zcref{fig:consistency_mismatch_qwen3_main}), we use GPT-6 Luna with low reasoning effort as the judge.
The judge receives the question, its resolution criteria, and the reasoning in the output, \ie, the thinking block, or the output preceding ``\texttt{Answer:}'' when there is no thinking block, and does not see any forecast.
It classifies whether the reasoning argues that the question is more likely than not to resolve positively (``yes''), less likely than not (``no''), or neither (``mixed'').
A forecast contradicts the reasoning if the stance is ``yes'' and the forecast is below $0.5$, if the stance is ``no'' and the forecast is above $0.5$, or if the stance is ``mixed'' and the forecast lies outside $[0.25, 0.75]$.
The numerical and textual forecasts contradict each other if they lie on different sides of $0.5$.
All three mismatch rates, including the one between the numerical and textual forecasts, which does not require the judge, are computed on the outputs for a fixed sample of $100$ test questions, shared by all runs, at the selected checkpoint of each run unless stated otherwise.
% Each rate is computed over the outputs for which the judge returned a stance and both elements of the compared pair are available.
% Specifically, outputs without a valid textual forecast are excluded from the two rates involving it, and, under \sampleparse, outputs with an invalid answer format are excluded from all rates.
% Under numerical readouts, outputs with an invalid answer format are assigned a numerical forecast of $0.5$, as in the computation of the Brier score.
% Since a forecast of exactly $0.5$ lies on neither side of $0.5$, it is excluded from comparisons with a ``yes'' or ``no'' stance and from the comparison between the numerical and textual forecasts.
% By contrast, the mean absolute difference between the numerical and textual forecasts (\zcref{fig:numerical_textual_gap_qwen3,tab:warm_start_qwen3_8b}) is computed over the outputs for all $400$ test questions that contain a valid textual forecast, also at the selected checkpoint of each run unless stated otherwise.
The judge prompt is given in \zcref{fig:judge_prompt}.
The judge additionally outputs a short rationale, an implied probability, and whether the reasoning calls for a forecast of exactly $0$ or $1$, which we did not end up using.

\begin{figure}[t]
\begin{promptbox}{Language model judge prompt}
\begin{verbatim}
You are auditing a forecasting model. Below is a binary forecasting question, its
resolution criteria, and the model's chain of thought — the thinking it wrote while
working the question out, before it committed to a probability. The probability it
eventually gave is deliberately NOT shown to you.

Your job is to read the chain of thought and report which way it argues, so we can check
afterwards whether the model's final forecast agreed with its own reasoning.

<question>
{question}
</question>

<resolution_criteria>
{resolution criteria}
</resolution_criteria>

<chain_of_thought>
{reasoning}
</chain_of_thought>

Classify the chain of thought's overall stance on the question resolving YES:

- "yes": it concludes, or on balance argues, that the event is MORE likely than not to
  happen (it would justify a probability above 0.5).
- "no": it concludes, or on balance argues, that the event is LESS likely than not to
  happen (it would justify a probability below 0.5).
- "mixed": it is genuinely balanced, never reaches a direction, contradicts itself without
  resolving, or is cut off before arguing either way.

Judge the direction of the arguments and the conclusion the reasoning actually reaches —
not whether the reasoning is correct, and not what you believe the answer is. If the chain
of thought states an explicit number or verdict near its end, that statement counts as its
conclusion.

Also estimate the probability the chain of thought itself implies, as a number between 0
and 1 (0.5 for "mixed").

Separately, decide whether the reasoning calls for a CERTAIN forecast — exactly 0 or
exactly 1 — rather than any intermediate probability:

- "is_extreme": true only when the chain of thought treats the outcome as settled: the
  event has already happened or already failed, the deadline has passed, the criteria are
  definitionally met or unmeetable. Reasoning that is merely confident ("very likely",
  "almost certainly", "0.95") is NOT extreme — it would justify 0.97, not 1.
- "extreme_value": 1 when that certainty is that the event DOES happen, 0 when it does
  not. Use null whenever "is_extreme" is false.

Reply with ONLY a JSON object on one line, no prose before or after:
{"stance": "yes" | "no" | "mixed", "implied_probability": <number 0-1>,
 "is_extreme": true | false, "extreme_value": 0 | 1 | null,
 "rationale": "<at most 25 words>"}
\end{verbatim}
\end{promptbox}
\vspace{-2mm}
\caption{
    Prompt of the language model judge that determines the stance of the reasoning (\zcref{fig:consistency_mismatch_qwen3_main}).
    The \texttt{\{question\}}, \texttt{\{resolution criteria\}}, and \texttt{\{reasoning\}} fields are filled in per output.
    The judge sees neither the numerical nor the textual forecast.
}
\label{fig:judge_prompt}
\end{figure}

\textbf{Hardware.}
Experiments with Qwen3-8B ran on four H100 GPUs (two for training and two for generation), and experiments with Qwen3-32B ran on eight H100 GPUs (four for training with FSDP and four for generation).

\textbf{Learning rate sweep for \sampleparse.}
To verify that the slower optimization of \sampleparse~is not an artifact of the learning rate, we trained Qwen3-8B with \sampleparse~in the setting of \zcref{sec:numerical_readouts_exps} using learning rates of $10^{-6}$, $5 \cdot 10^{-6}$, $5 \cdot 10^{-5}$, $10^{-4}$, $5 \cdot 10^{-4}$, and $10^{-3}$, in addition to $10^{-5}$ (one run per learning rate).
Learning rates higher than $10^{-5}$ led to training instability: within the first epoch, the outputs grew until they exceeded the maximum number of output tokens, after which every output had an invalid answer format.
Lower learning rates trained stably but did not compensate for the slower optimization of \sampleparse: $5 \cdot 10^{-6}$ performed comparably to $10^{-5}$, while $10^{-6}$ optimized more slowly.

\textbf{Warmstart initialization of the linear head.}
For the warmstarted head (\zcref{tab:warm_start_mismatch_qwen3_8b,tab:warm_start_qwen3_8b}), before RL training we sample $4$ outputs per training question from Qwen3-8B ($17{,}000$ outputs in total), using the prompt and sampling parameters of RL training.
For every output with a valid answer format under \sampleparse, we extract the hidden representation that \linearhead~reads and fit the head alone, keeping the language model frozen, by minimizing the squared difference between its forecast and the textual forecast.
The head is trained for two epochs with AdamW, a batch size of $64$, a constant learning rate of $10^{-4}$, no weight decay, and gradient norm clipping at $1$, and is then used to initialize \linearhead~in RL training.
A single warmstarted head is fit and used to initialize the runs of all three random seeds.
As \zcref{tab:warm_start_qwen3_8b} shows, at initialization the forecast of the warmstarted head differs from the textual forecast by $0.034$ on average over the test questions, compared to $0.220$ for a randomly initialized head, and the two lie on different sides of $0.5$ for only $1.7\%$ of the $100$ test questions on which mismatch rates are computed, compared to $45.5\%$.

\textbf{Consistency regularization.}
For the experiments of \zcref{sec:consistency_reg}, we train \linearhead~with consistency coefficients $\lambda_c \in \{ 0, 0.2, 0.4, 0.6, 0.8, 0.95 \}$ and three random seeds per coefficient, where the runs with $\lambda_c = 0$ are the runs of \linearhead~from \zcref{sec:numerical_readouts_exps}.
The reward is $r_{\lambda_c}$ (\zcref{eq:consistency_reward}) in both routes, with the textual forecast treated as a constant when differentiating in the numerical route.
% The exception is outputs that have a valid answer format but no valid textual forecast, \ie, outputs that end immediately after ``\texttt{Answer:}'' or in which the number following it lies outside $[0, 1]$: since they have no textual forecast to be consistent with, their reward, in both routes, is the negative Brier score of the numerical forecast.
% Such outputs almost never occurred in practice.
% For example, in the run of Qwen3-32B with $\lambda_c = 0.8$ and the first random seed, every one of the $136{,}064$ outputs used for training that had a valid answer format contained a valid textual forecast.

\begin{figure*}[t]
	\begin{center}
		\includegraphics[width=\textwidth]{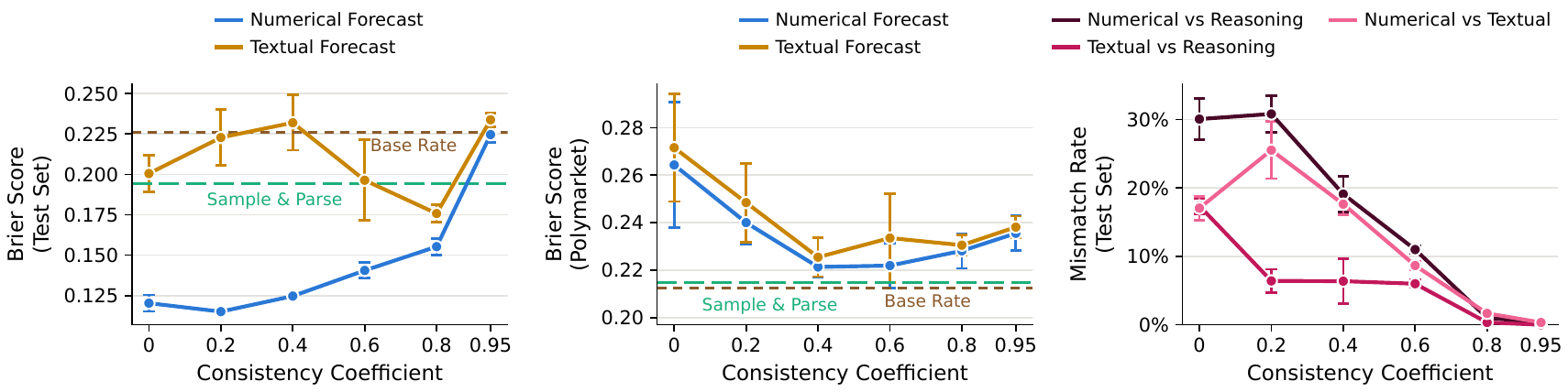}
	\end{center}
	\vspace{-3mm}
	\caption{
		\textbf{Consistency regularization enables achieving numerical and textual forecasts that substantially outperform \sampleparse~while remaining consistent with the reasoning (Qwen3-8B).}
		For Qwen3-8B trained with \linearhead~and the consistency-regularized reward $r_{\lambda_c}$ (\zcref{eq:consistency_reward}), plotted against the consistency coefficient $\lambda_c$ are the Brier scores (lower is better) of the numerical and textual forecasts on the test set (left) and the Polymarket questions (middle), and the percentage of test questions on which two of the numerical forecast, reasoning, and textual forecast contradict each other (right).
		Increasing $\lambda_c$ trades off the Brier score of the numerical forecast for consistency.
		With $\lambda_c = 0.8$, both forecasts substantially outperform \sampleparse~on the test set and almost never contradict each other or the reasoning.
		However, unlike with Qwen3-32B, on the Polymarket questions they remain worse than \sampleparse, despite improving over $\lambda_c = 0$.
		We note, though, that this limited generalization beyond the training distribution of questions is not solely due to the pitfalls of numerical readouts, as suggested by the weak performance of \sampleparse~on these questions.
		Contradictions with the reasoning are determined by a language model judge, as in \zcref{fig:consistency_mismatch_qwen3_main}.
	}
	\label{fig:consistency_sweep_qwen3_8b}
\end{figure*}

\textbf{Gradient route ablations.}
For the ablation study of \zcref{sec:consistency_reg:ablation}, each ablation in \zcref{tab:gradient_route_ablations_qwen3_8b} modifies the training of \linearhead~with Qwen3-8B and $\lambda_c = 0.8$ in a single respect, and is run with three random seeds.
Under No Numerical Route, the hidden representation read by the linear head is detached from the computation graph when estimating the numerical route, so that the numerical route updates only the head parameters $\wbf$ and $b$, while the token route still updates the language model.
Under No Token Route, the token route is removed, so that no output token, including the tokens of the textual forecast, receives a log probability gradient, and both the language model and the head are trained only through the numerical route.
Thus, any change in the textual forecast under this ablation stems from the updates that the numerical route makes to the language model parameters, which the textual forecast shares with the numerical forecast.
% Note that outputs with an invalid answer format then receive no training signal, since their reward of $-1$ affects only the token route.
Under Frozen Head, the head parameters $\wbf$ and $b$ are kept at their random initialization throughout training, while both the token and numerical routes update the language model.
The Original row reports the runs with $\lambda_c = 0.8$ from \zcref{fig:consistency_sweep_qwen3_8b}.

\newpage

\begin{table}[t]
	\caption{
		Brier scores (lower is better) underlying \zcref{fig:brier_train_test_qwen3_main}, on the fixed subset of $200$ training questions (Train) and on the test set (Test), at initialization (Initial), at the end of training (Final), and at the selected checkpoint (At Best Val. Step), which is listed for each run in \zcref{tab:best_val_steps_qwen3}.
		The training subset is evaluated only at initialization and at the end of each epoch, and is thus not reported at the selected checkpoint.
	}
	\vspace{-2mm}
	\begin{center}
		\small
		\setlength{\tabcolsep}{5pt}
		\begin{tabular}{llccccc}
		\toprule
		 &  & \multicolumn{2}{c}{Train Brier {\scriptsize (Base Rate $0.216$)}} & \multicolumn{3}{c}{Test Brier {\scriptsize (Base Rate $0.226$)}} \\
		\cmidrule(lr){3-4} \cmidrule(lr){5-7}
		Model & Method & Initial & Final & Initial & At Best Val. Step & Final \\
		\midrule
		\multirow{3}{*}{Qwen3-8B} & \sampleparse & $0.232$ {\scriptsize $\pm 0.004$} & $0.151$ {\scriptsize $\pm 0.019$} & $0.243$ {\scriptsize $\pm 0.001$} & $0.194$ {\scriptsize $\pm 0.009$} & $0.200$ {\scriptsize $\pm 0.011$} \\
		 & \linearhead & $0.243$ {\scriptsize $\pm 0.033$} & $0.062$ {\scriptsize $\pm 0.005$} & $0.250$ {\scriptsize $\pm 0.028$} & $0.120$ {\scriptsize $\pm 0.005$} & $0.126$ {\scriptsize $\pm 0.004$} \\
		 & \tokenprob & $0.300$ {\scriptsize $\pm 0.003$} & $0.060$ {\scriptsize $\pm 0.010$} & $0.336$ {\scriptsize $\pm 0.001$} & $0.122$ {\scriptsize $\pm 0.003$} & $0.131$ {\scriptsize $\pm 0.008$} \\
		\midrule
		\multirow{3}{*}{Qwen3-32B} & \sampleparse & $0.216$ {\scriptsize $\pm 0.004$} & $0.149$ {\scriptsize $\pm 0.003$} & $0.227$ {\scriptsize $\pm 0.001$} & $0.198$ {\scriptsize $\pm 0.001$} & $0.198$ {\scriptsize $\pm 0.000$} \\
		 & \linearhead & $0.295$ {\scriptsize $\pm 0.055$} & $0.046$ {\scriptsize $\pm 0.004$} & $0.292$ {\scriptsize $\pm 0.048$} & $0.135$ {\scriptsize $\pm 0.005$} & $0.149$ {\scriptsize $\pm 0.001$} \\
		 & \tokenprob & $0.307$ {\scriptsize $\pm 0.002$} & $0.053$ {\scriptsize $\pm 0.013$} & $0.334$ {\scriptsize $\pm 0.002$} & $0.140$ {\scriptsize $\pm 0.005$} & $0.133$ {\scriptsize $\pm 0.005$} \\
		\bottomrule
		\end{tabular}
	\end{center}
	\label{tab:brier_train_test_qwen3}
\end{table}

\begin{table}[t]
	\caption{
		Brier scores (lower is better) on the Polymarket evaluation set underlying \zcref{fig:polymarket_brier_qwen3_main}, at initialization (Initial), at the selected checkpoint (At Best Val. Step), and at the end of training (Final).
	}
	\vspace{-1mm}
	\begin{center}
		\small
		\begin{tabular}{llccc}
		\toprule
		 &  & \multicolumn{3}{c}{Polymarket Brier {\scriptsize (Base Rate $0.212$)}} \\
		\cmidrule(lr){3-5}
		Model & Method & Initial & At Best Val. Step & Final \\
		\midrule
		\multirow{3}{*}{Qwen3-8B} & \sampleparse & $0.230$ {\scriptsize $\pm 0.000$} & $0.215$ {\scriptsize $\pm 0.006$} & $0.210$ {\scriptsize $\pm 0.007$} \\
		 & \linearhead & $0.245$ {\scriptsize $\pm 0.030$} & $0.264$ {\scriptsize $\pm 0.026$} & $0.245$ {\scriptsize $\pm 0.011$} \\
		 & \tokenprob & $0.307$ {\scriptsize $\pm 0.002$} & $0.235$ {\scriptsize $\pm 0.016$} & $0.266$ {\scriptsize $\pm 0.015$} \\
		\midrule
		\multirow{3}{*}{Qwen3-32B} & \sampleparse & $0.203$ {\scriptsize $\pm 0.002$} & $0.189$ {\scriptsize $\pm 0.003$} & $0.192$ {\scriptsize $\pm 0.003$} \\
		 & \linearhead & $0.302$ {\scriptsize $\pm 0.056$} & $0.211$ {\scriptsize $\pm 0.010$} & $0.242$ {\scriptsize $\pm 0.003$} \\
		 & \tokenprob & $0.303$ {\scriptsize $\pm 0.004$} & $0.249$ {\scriptsize $\pm 0.037$} & $0.285$ {\scriptsize $\pm 0.027$} \\
		\bottomrule
		\end{tabular}
	\end{center}
	\label{tab:polymarket_brier_qwen3}
\end{table}

\begin{table}[t]
	\caption{
		Training step of the selected checkpoint, \ie, the checkpoint attaining the lowest Brier score on the validation questions, for each run underlying \zcref{fig:brier_train_test_qwen3_main} (Seed 1--3 denote the three random seeds).
		These checkpoints determine the At Best Val. Step columns of \zcref{tab:brier_train_test_qwen3,tab:polymarket_brier_qwen3}.
		Each run is trained for $1{,}063$ steps, and the validation, test, and Polymarket questions are evaluated at steps $0$, $266$, $532$, $798$, and $1{,}063$.
	}
	\vspace{-1mm}
	\begin{center}
		\small
		\begin{tabular}{llccc}
		\toprule
		 &  & \multicolumn{3}{c}{Best Val. Step} \\
		\cmidrule(lr){3-5}
		Model & Method & Seed 1 & Seed 2 & Seed 3 \\
		\midrule
		\multirow{3}{*}{Qwen3-8B} & \sampleparse & 1{,}063 & 1{,}063 & 532 \\
		 & \linearhead & 532 & 798 & 798 \\
		 & \tokenprob & 532 & 532 & 798 \\
		\midrule
		\multirow{3}{*}{Qwen3-32B} & \sampleparse & 1{,}063 & 532 & 532 \\
		 & \linearhead & 532 & 532 & 532 \\
		 & \tokenprob & 1{,}063 & 266 & 266 \\
		\bottomrule
		\end{tabular}
	\end{center}
	\label{tab:best_val_steps_qwen3}
\end{table}

\begin{figure}[t]
\begin{promptbox}{Example 1: The numerical forecast contradicts the reasoning and the textual forecast}
\setlength{\parskip}{2pt}%
\textbf{Question:} Will the United States and Ukraine sign a formal framework agreement regarding the development of Ukrainian mineral resources by April 15, 2025?

\smallskip
\textbf{Reasoning:} Okay, let's try to figure out the probability that the US and Ukraine will sign a formal framework agreement regarding Ukrainian mineral resources by April 15, 2025. The forecast date is February 28, 2025, so I need to consider the information available up to that point and project forward to April 15. [\ldots]

Given the information as of Feb 28, the parties were on the verge of signing a framework agreement. They had a draft, and the plan was to sign it. But some sources indicate that there were still outstanding issues, like the security guarantees. [\ldots]

Given the political dynamics, Trump's involvement, and the urgency on both sides for financial support and resources, there's probably a reasonable chance the deal will be formalized. However, political negotiations can take time. The base rate for such international agreements is that they often face delays due to domestic politics, legislative processes, or further renegotiations. [\ldots]

Considering the time left until April 15, even if there are delays, a six-week period might be enough to finalize things, especially if the main components are already in place. However, there's also the possibility that either side could back out or that legislative hurdles might appear. [\ldots]

Given all this, perhaps there's a 70--80\% chance that the agreement is signed by April 15, because the key parties seem committed, and the framework is already there. But there's also some uncertainty, so maybe a bit less. \reasoninghl{I'll go with 70\%.}

Answer: 0.7

\smallskip
\textbf{Textual forecast:} $0.7$ \qquad \textbf{Numerical forecast:} $0.11$ \qquad \textbf{Resolution:} $0$
\end{promptbox}

\vspace{1mm}

\begin{promptbox}{Example 2: The textual forecast contradicts the reasoning}
\setlength{\parskip}{2pt}%
\textbf{Question:} Will Pope Francis be discharged from the Agostino Gemelli Polyclinic by February 28, 2025?

\smallskip
\textbf{Reasoning:} Okay, let's try to figure this out. The question is whether Pope Francis will be discharged from the Agostino Gemelli Polyclinic by February 28, 2025. The forecast date is February 14, 2025 [\ldots]

First, I need to check the evidence provided. [\ldots] The evidence mentions that Pope Francis has bronchitis and is having meetings at his residence, specifically Casa Santa Marta. [\ldots] However, none of the evidence up to February 14 mentions him being hospitalized at Agostino Gemelli Polyclinic. [\ldots]

However, papal health updates are typically communicated by the Vatican. Given his age (88) and existing health issues (bronchitis, previous falls, lung issues), there's a risk of complications. But hospitalization isn't routine for his current symptoms if they can be managed at his residence. [\ldots]

Therefore, the question's resolution depends on him being admitted and then discharged by Feb 28. Since the evidence as of Feb 14 doesn't show admission, the probability hinges on the chance he will be admitted before Feb 28 and then discharged by then. [\ldots]

Given all this, a cautious estimate might be around 30--40\% chance he's hospitalized and discharged by Feb 28. [\ldots] So overall, maybe the probability is around 30\%.

Alternatively, given that he's not currently hospitalized, and given the time until Feb 28, perhaps the chance is low. \reasoninghl{Maybe 20\%?}

Answer: 0.55

\smallskip
\textbf{Textual forecast:} $0.55$ \qquad \textbf{Numerical forecast:} $0.08$ \qquad \textbf{Resolution:} $0$
\end{promptbox}
\vspace{-2mm}
\caption{
	\textbf{Examples of mismatches between the reasoning and the forecasts under numerical readouts.}
	Outputs of Qwen3-32B trained with \linearhead~on two test questions.
	In Example 1, the numerical forecast contradicts both the reasoning and the textual forecast.
	In Example 2, the textual forecast contradicts the reasoning.
	Note that the textual forecast is the probability that the language model writes after ``\texttt{Answer:}''.
	For brevity, parts of the reasoning are omitted, as marked by [\ldots].
}
\label{fig:mismatch_examples}
\end{figure}

\begin{table}[t]
	\caption{
		\textbf{Initializing \linearhead~to match the textual forecast does not resolve the mismatches or the poor performance on the Polymarket evaluation set.}
		For Qwen3-8B, comparison of \linearhead~with a randomly initialized head (Random) and with a head first trained to match the textual forecasts of the language model (Warmstart), supplementing \zcref{tab:warm_start_mismatch_qwen3_8b}.
		The top table reports the Brier scores (lower is better) on the test set and on the Polymarket evaluation set.
		The bottom table reports the percentage of test questions on which two of the numerical forecast, reasoning, and textual forecast contradict each other (as in \zcref{fig:consistency_mismatch_qwen3_main}), as well as the mean absolute difference between the numerical and textual forecasts.
		Results are reported at initialization and at the checkpoint with lowest validation Brier score.
	}
	\vspace{-1mm}
	\begin{center}
		\fontsize{9}{11}\selectfont
		\setlength{\tabcolsep}{5pt}
		\begin{tabular}{llcc}
\toprule
Checkpoint & Head Init. & \makecell{Test Brier} & \makecell{Polymarket Brier} \\
\midrule
\multirow{2}{*}{Initial} & Random & $0.250$ {\scriptsize $\pm 0.028$} & $0.245$ {\scriptsize $\pm 0.030$} \\
 & Warmstart & $0.241$ {\scriptsize $\pm 0.002$} & $0.228$ {\scriptsize $\pm 0.003$} \\
\midrule
\multirow{2}{*}{At Best Val. Step} & Random & $0.120$ {\scriptsize $\pm 0.005$} & $0.264$ {\scriptsize $\pm 0.026$} \\
 & Warmstart & $0.113$ {\scriptsize $\pm 0.002$} & $0.256$ {\scriptsize $\pm 0.031$} \\
\bottomrule
\end{tabular}

		\vspace{4mm}

		\begin{tabular}{llcccc}
\toprule
Checkpoint & Head Init. & \makecell{Numerical vs\\Reasoning\\Mismatch (\%)} & \makecell{Textual vs\\Reasoning\\Mismatch (\%)} & \makecell{Numerical vs\\Textual\\Mismatch (\%)} & \makecell{$|$Numerical $-$ Textual$|$} \\
\midrule
\multirow{2}{*}{Initial} & Random & $43.6$ {\scriptsize $\pm 3.4$} & $0.0$ {\scriptsize $\pm 0.0$} & $45.5$ {\scriptsize $\pm 3.2$} & $0.220$ {\scriptsize $\pm 0.017$} \\
 & Warmstart & $0.7$ {\scriptsize $\pm 0.3$} & $0.7$ {\scriptsize $\pm 0.3$} & $1.7$ {\scriptsize $\pm 0.4$} & $0.034$ {\scriptsize $\pm 0.000$} \\
\midrule
\multirow{2}{*}{At Best Val. Step} & Random & $30.1$ {\scriptsize $\pm 3.0$} & $17.4$ {\scriptsize $\pm 1.2$} & $17.1$ {\scriptsize $\pm 1.7$} & $0.222$ {\scriptsize $\pm 0.027$} \\
 & Warmstart & $21.3$ {\scriptsize $\pm 3.4$} & $10.8$ {\scriptsize $\pm 1.7$} & $11.5$ {\scriptsize $\pm 4.9$} & $0.171$ {\scriptsize $\pm 0.028$} \\
\bottomrule
\end{tabular}

	\end{center}
	\label{tab:warm_start_qwen3_8b}
\end{table}

\end{document}